\pdfoutput=1
\documentclass{article}

\usepackage{microtype}
\usepackage{graphicx}
\usepackage{subcaption}
\usepackage{booktabs}
\usepackage[table]{xcolor}
\definecolor{ptqours}{RGB}{242,241,255}
\definecolor{ptqmodel}{RGB}{242,242,242}

\usepackage{hyperref}

\newcommand{\proj}{\operatorname{Proj}}

\usepackage[preprint]{icml2027}

\usepackage{amsmath}
\usepackage{amssymb}
\usepackage{mathrsfs}
\usepackage{mathtools}
\usepackage{amsthm}
\usepackage{array}\usepackage{arydshln}

\usepackage{enumitem}
\usepackage{flushend}

\usepackage[capitalize,noabbrev]{cleveref}

\theoremstyle{plain}
\newtheorem{theorem}{Theorem}[section]
\newtheorem{proposition}[theorem]{Proposition}
\newtheorem{lemma}[theorem]{Lemma}

\theoremstyle{definition}

\newtheoremstyle{boldremark}{\topsep}{\topsep}{\normalfont}{}{\bfseries}{.}{.5em}{\thmname{#1}\thmnumber{ #2}\thmnote{ (#3)}}\theoremstyle{boldremark}
\newtheorem{remark}[theorem]{Remark}

\usepackage[textsize=tiny]{todonotes}

\icmltitlerunning{DuetQ: Jointly Optimizing Codebooks and Assignments for Low-Bit Quantization}

\begin{document}

\twocolumn[
  \icmltitle{DuetQ: Jointly Optimizing Codebooks and Assignments\texorpdfstring{\\}{ }for Low-Bit Post-Training Quantization}

    \icmlsetsymbol{equal}{*}
    
    \begin{icmlauthorlist}
      \icmlauthor{Zhexuan Gu}{equal,polyU}
      \icmlauthor{Zonglin Yang}{equal,polyU}
      \icmlauthor{Guan Wang}{polyU}
      \icmlauthor{Yancheng Yuan}{polyU}
    \end{icmlauthorlist}
    
    \icmlaffiliation{polyU}{%
      Department of Applied Mathematics,
      The Hong Kong Polytechnic University,
      Hong Kong%
    }

    \icmlcorrespondingauthor{Yancheng Yuan}{yancheng.yuan@polyu.edu.hk}
    
    \icmlkeywords{Post-Training Quantization, Large Language Models,
                  Model Compression, Nonconvex Optimization}

    \vskip 0.3in
]

\printAffiliationsAndNotice{\icmlEqualContribution}

\begin{abstract}
Post-training quantization (PTQ) substantially reduces the deployment costs of large language models (LLMs), yet preserving model quality remains challenging at extremely low bit widths. In this paper,
we propose DuetQ, an efficient optimization framework that jointly optimizes the codebooks and assignments for PTQ. The key idea is to decouple continuous layer-wise reconstruction loss from discrete quantization by an equivalent reformulation. Importantly,
the resulting quantization subproblems admit exact solutions for both affine quantizers and nonuniform scalar codebooks.
We establish the convergence of the DuetQ method for PTQ. Moreover, we establish an asymptotic R-linear rate of the sequence generated by DuetQ, which justifies its efficiency for PTQ from the theoretical perspective.   
Extensive experiments across three LLMs with model parameters from 1B to 14B demonstrate that DuetQ consistently outperforms competing PTQ baselines in both perplexity and average zero-shot task accuracy.
We also extend DuetQ to diffusion transformers, achieving superior fidelity to full-precision image generations under 4-bit weight quantization.
We release quantized checkpoints for Mistral-7B and PixArt-$\Sigma$ at \url{https://huggingface.co/Pi-y}.
\end{abstract}

\section{Introduction}
\label{sec:intro}

Empirical scaling laws~\cite{kaplan2020scaling} have motivated continued growth in model capacity and training resources, contributing to the development of increasingly capable large language models (LLMs)~\cite{brown2020language,team2026kimi}.
However, their substantial memory and computational costs make the deployment on resource-constrained hardware challenging~\cite{frantar2023gptq,lin2024awq}.
Two obstacles are particularly important: the memory capacity required to store model parameters and runtime states, including the key--value (KV) cache~\cite{kwon2023efficient}, and the computational
and memory-bandwidth demands that limit inference speed~\cite{frantar2023gptq,lin2024awq}.
These constraints motivate model compression methods that reduce deployment costs while preserving model capabilities.

Model compression addresses these challenges through pruning, knowledge distillation, and quantization.
Pruning exploits parameter redundancy by removing less important weights~\cite{lecun1989optimal,han2016deep,frantar2023sparsegpt}.
Although sparse representations can reduce storage requirements, translating unstructured sparsity into inference speedups requires appropriate kernels or hardware support.
Knowledge distillation trains a compact student model to reproduce the predictions of a larger teacher, reducing deployment costs at the expense of additional training~\cite{hinton2015distilling}.
Quantization offers a particularly attractive alternative by representing high-precision weights and, optionally, activations with fewer bits.
Beyond reducing memory requirements, low-bit representations can accelerate inference by reducing memory traffic and enable efficient low-precision arithmetic~\cite{jacob2018quantization}.
With suitable hardware support, reduced-precision arithmetic can also reduce the energy cost of computation~\cite{horowitz2014computing}.

Model quantization for neural networks is commonly categorized into quantization-aware training (QAT) and post-training quantization (PTQ), alongside native low-precision pretraining that trains models directly in narrow formats such as NVFP4 to improve computational efficiency while preserving model quality~\cite{abecassis2025pretraining}.

QAT instead adapts model weights to quantization effects during training or fine-tuning.
To overcome the non-differentiability of hard rounding, QAT commonly employs straight-through
estimators~\cite{bengio2013estimating} or differentiable approximations to quantization~\cite{gong2019differentiable}.
Nevertheless, large-scale pretraining remains computationally demanding, and QAT requires additional training to adapt model weights to quantization.
These costs motivate PTQ methods that compress existing pretrained models using limited calibration data and computation.

Reconstruction error provides a common principle for calibration-based PTQ.
GPTQ~\cite{frantar2023gptq} compensates for layer-wise quantization errors, while SignRound~\cite{cheng2024optimize} and TesseraQ~\cite{li2024tesseraq} optimize quantization parameters through block-wise reconstruction.
These methods have enabled near-lossless 4-bit weight quantization in many settings~\cite{frantar2023gptq,cheng2024optimize}.
However, their affine quantizers constrain the reconstruction levels to an equally spaced grid.
This restriction becomes particularly consequential at 2 bits, where each group has only four levels to represent its weights.
Nonuniform scalar codebooks~\cite{kim24squeeze,kim2025guidedquant} offer a more flexible representation by allowing these levels to adapt independently.
Learning such codebooks requires optimizing discrete weight assignments together with continuous code values.

In this paper, we propose DuetQ, an efficient optimization framework that jointly optimizes the codebooks and assignments for PTQ. The key idea is to decouple the continuous layer-wise reconstruction loss from discrete quantization via an equivalent reformulation and apply the alternating direction method of multipliers (ADMM) framework to separate reconstruction optimization from the quantized representation. Importantly, the resulting quantization subproblems admit exact solutions for both affine quantizers and nonuniform
scalar codebooks, and the subproblems corresponding to the reconstruction only require solving linear systems of moderate sizes. We establish the convergence and convergence rate of the DuetQ method for PTQ. Moreover, 
extensive experiments on OLMo-1B, Mistral-7B, and Qwen3-14B demonstrate the superior performance of quantized models obtained by our DuetQ method at 2 and 3 bits against established state-of-the-art PTQ baselines. We further extend DuetQ to diffusion transformers and achieve better performance in 4 bit quantized model, compared to the popular ViDiT-Q method~\cite{zhao2025viditq}.

Our main contributions are summarized as follows.
\begin{enumerate}
\item We propose DuetQ, an efficient optimization framework that jointly optimizes the
codebooks and assignments for PTQ
with nonuniform codebooks and affine quantizers, where all subproblems admit exact solutions efficiently.
\item We establish the convergence of the sequence generated by DuetQ for solving the nonconvex reconstruction problem, together with an asymptotic R-linear convergence rate. 
\item Extensive Experiments on OLMo-1B, Mistral-7B, and Qwen3-14B demonstrate the superior performance of quantized models obtained by our DuetQ method at 2 and 3 bits against established state-of-the-art PTQ baselines.
\item We further extend DuetQ to diffusion transformers. In a matched W4A16 evaluation of PixArt-$\Sigma$~\cite{chen2024pixart} on 10,000 COCO captions, DuetQ demonstrates better performance than ViDiT-Q~\cite{zhao2025viditq}.
\end{enumerate}

\section{Background}
\label{sec:background}

\textbf{Affine Quantization and Nonuniform Scalar Codebooks.}
Affine quantization, adopted by methods such as GPTQ~\cite{frantar2023gptq}, represents weights using equally spaced reconstruction levels.
Given a weight vector $w\in\mathbb{R}^{d}$, a bit width $b$, a scale $s>0$, and a zero point $z\in\mathbb{R}$, quantization followed by dequantization yields
\[
\widehat{w}_{i}
=
s\left[
\operatorname{clip}\left(
\left\lfloor \frac{w_i}{s}+z\right\rceil,
0,\,2^b-1
\right)-z
\right],
\]
where $\lfloor\cdot\rceil$ denotes rounding to the nearest integer.
A nonuniform scalar codebook instead represents each weight by a $b$-bit index into $2^b$ independently optimized scalar values.
Each quantization group stores its code values in place of an affine scale and zero point.
The additional overhead is small when the bit width is low and sufficiently many weights share the codebook.

\textbf{Outlier Mitigation.}
AWQ~\cite{lin2024awq} uses activation statistics to identify salient weight channels and protects them through channel-wise scaling.
Rotation-based methods mitigate outliers by redistributing large-magnitude components across coordinates.
QuIP\#~\cite{tseng2024quip} and QuaRot~\cite{ashkboos2024quarot} use randomized Hadamard transforms, while SpinQuant~\cite{liu2025spinquant} learns orthogonal
rotations to mitigate the impact of outliers on quantization.

\textbf{Layer-wise Optimization and Block-wise Reconstruction.}
Layer-wise optimization exploits the quadratic structure of linear-layer reconstruction.
GPTQ and its successors~\cite{frantar2023gptq,li2025gptaq,li2026rethinking} sequentially round weights and adjust the remaining unquantized weights to compensate for the resulting error.
QuIP~\cite{chee2023quip} derives error feedback from an $LDL^{\top}$ factorization of the proxy Hessian, while QuIP\#~\cite{tseng2024quip} extends this framework with lattice-based vector quantization.

For nonuniform scalar codebooks, SqueezeLLM~\cite{kim24squeeze}, LeanQuant~\cite{zhang2025leanquant}, and GuidedQuant with LNQ~\cite{kim2025guidedquant} use sensitivity-weighted clustering or alternating updates of code values and assignments.

At the decoder-block level, reconstruction methods optimize quantization parameters by backpropagating the loss
\[
\min_{\theta}
\left\|\widehat B(X;W,\theta)-B(X;W)\right\|_F^2,
\]
where $X$ contains calibration inputs, $W$ denotes pretrained weights, and $B$ and $\widehat B$ are full-precision and quantized \mbox{decoder blocks}.
The parameters $\theta$ include scales, zero points, or adaptive rounding variables, as in FlexRound~\cite{lee2023flexround}, SignRound~\cite{cheng2024optimize}, and TesseraQ~\cite{li2024tesseraq}.
OmniQuant~\cite{shao2024omniquant} learns weight clipping and channel-wise activation scaling and shifting.
CBQ~\cite{ding2025cbq} extends reconstruction across multiple blocks to capture cross-block dependencies.

\section{Method}
\label{sec:method}
We introduce DuetQ, a unified framework for layer-wise post-training quantization that supports both nonuniform scalar codebooks and affine quantizers.
DuetQ decouples the continuous reconstruction objective from the nonconvex quantization constraint, yielding a projection subproblem that jointly optimizes reconstruction levels and weight assignments. Fortunately, this nonconvex subproblem admits a global solution in an efficient way.

\subsection{Layer-wise Reconstruction}

Let $X\in\mathbb{R}^{N\times d}$ contain the calibration inputs to a linear layer, and let $W\in\mathbb{R}^{d\times m}$ denote its pretrained weights, with each column corresponding to one output channel. We consider the layer-wise reconstruction problem
\begin{equation}
\label{eq:linear_obj}
\min_{\widehat W\in\mathcal C_K}
\frac{1}{2}\left\|X\widehat W-XW\right\|_F^2,
\end{equation}
where $K=2^b$ is the number of available quantization levels at bit width $b$, and $\mathcal C_K$ contains matrices with at most $K$ distinct values in each column.

For each output channel $j$, we introduce a scalar codebook containing at most $K$ distinct values,
\begin{equation}
\label{eq:channel_codebook_def}
\mathcal Q_j=\{Q_{j1},\ldots,Q_{jK}\},
\hspace{0.65em}
\mathcal C(\mathcal Q_j)=\underbrace{\mathcal Q_j \times \cdots \times \mathcal Q_j}_d.
\end{equation}
Here, $\mathcal C(\mathcal Q_j)$ is the set of feasible reconstructed channel weights: every entry is selected from $\mathcal Q_j$. 

A common approach decouples the codebook values from the weight-to-code assignments. Let $c_j\in\mathbb{R}^{K}$ collect the codebook values and $P_j\in\{0,1\}^{d\times K}$ encode the assignments, with exactly one nonzero entry in each row. Then $\widehat w_j=P_jc_j$. Since~\eqref{eq:linear_obj} is separable across output channels, each channel can be optimized through
\begin{equation}
\label{eq:channel_assignment_codebook}
\min_{P_j,c_j}
\frac{1}{2}\left\|XP_jc_j-Xw_j\right\|_2^2.
\end{equation}
LNQ~\cite{kim2025guidedquant} follows this approach, alternating a closed-form least-squares update of $c_j$ with coordinate-descent updates of $P_j$. 

\begin{algorithm}[ht!]
\caption{DuetQ with Final Codebook Refinement}
\label{alg:admmqplus}
\begin{algorithmic}[1]
\REQUIRE Pretrained weights $W$, Hessian $H\succeq0$, codebook size $K$, positive penalties $\{\sigma_k\}$, maximum number of iterations $T$, tolerance $\varepsilon$.
\ENSURE Quantized weights, codebooks, and assignments.
\STATE \textbf{Phase I: DuetQ}
\STATE Initialize $\widehat W^0\gets W$, $Z^0\gets0$, and $C\gets HW$.
\FOR{$k=0,\ldots,T-1$}
\STATE $A^k\gets\widehat W^k+Z^k/\sigma_k$.
\STATE Jointly update codebooks and assignments by exact one-dimensional $K$-means:
\STATE $\displaystyle (Y^{k+1},\mathcal Q^{k+1})\in\arg\min_{\mathcal Q,\,Y\in\mathcal C(\mathcal Q)}\|Y-A^k\|_F^2$.
\STATE Solve for $\widehat W^{k+1}$:
\STATE $\displaystyle (H+\sigma_k I)\widehat W^{k+1}=C+\sigma_kY^{k+1}-Z^k$.
\STATE $Z^{k+1}\gets Z^k+\sigma_k(\widehat W^{k+1}-Y^{k+1})$.
\STATE $\tau\gets k+1$.
\IF{$r_{\mathrm{KKT}}^{\tau}\leq\varepsilon$}
    \STATE \textbf{break}
\ENDIF 
\ENDFOR
\STATE Project $\widehat W^\tau$ onto $\mathcal C_K$ by exact one-dimensional $K$-means to obtain $\widetilde{Y}^\tau$ and the assignment matrix $P_j$ for each output channel $j$.
\STATE \textbf{Phase II: Final Codebook Refinement}
\STATE Refit each codebook $c_j$ by solving \eqref{eq:channel_assignment_codebook} with $P_j$ fixed.
\STATE \textbf{return} quantized weights $P_jc_j$, codebooks $c_j$, and assignments $P_j$ for all $j$.
\end{algorithmic}
\end{algorithm}

\subsection{DuetQ}
Let $\mathcal Q=(\mathcal Q_1,\ldots,\mathcal Q_m)$ collect the channel codebooks, each containing at most $K$ values, and let $\mathcal C(\mathcal Q)=\mathcal C(\mathcal{Q}_{1})\times\cdots\times\mathcal C(\mathcal{Q}_m)$. We introduce an auxiliary matrix $Y$ to equivalently reformulate the problem \eqref{eq:linear_obj} as:
\begin{equation}
\label{eq:admmq+_model}
\begin{array}{ll}
\min\limits_{\widehat W,Y,\mathcal Q}
& \frac{1}{2}\left\|X\widehat W-XW\right\|_F^2\\
\mathrm{s.t.} & Y\in\mathcal C(\mathcal Q),\\
              & \widehat W=Y.
\end{array}
\end{equation}
With dual variable $Z\in\mathbb R^{d\times m}$ and penalty $\sigma>0$, the augmented Lagrangian is defined as
\begin{equation}
\label{eq:aug_lag}
\begin{aligned}
L_\sigma(\widehat W,Y,\mathcal Q;Z)
&=\tfrac{1}{2}\|X\widehat W-XW\|_F^2\\
&\quad+\mathbb I_{\mathcal C(\mathcal Q)}(Y)+\langle Z,\widehat W-Y\rangle_F\\
&\quad+\tfrac{\sigma}{2}\|\widehat W-Y\|_F^2,
\end{aligned}
\end{equation}
where the indicator is zero on the feasible set and $+\infty$ otherwise. At each iteration, DuetQ jointly updates the representable weights $Y$ and codebooks $\mathcal Q$, then updates the continuous weights $\widehat W$ and dual variable $Z$, as summarized in Algorithm~\ref{alg:admmqplus}. 
The joint quantization subproblem admits an exact solution for nonuniform scalar codebooks via one-dimensional $K$-means.
We next derive this solution and subsequently extend our framework to affine quantizers by imposing an equal-spacing constraint on the reconstruction levels.
Writing $H=X^\top X$, the continuous step reuses an eigendecomposition of $H$ across iterations without explicitly forming a dense inverse.

\textbf{Loss-aware Hessian.}
Ordinary reconstruction~\eqref{eq:admmq+_model} weights all output errors equally, without accounting for their influence on the final task loss. Following GuidedQuant~\cite{kim2025guidedquant}, we weight these errors using gradients of the pretrained model's calibration loss $l$. Let $M=XW$ and $S=\partial\ell/\partial M$, with $S$ evaluated at the pretrained model and held fixed during quantization. The resulting objective is
\begin{equation}
\label{eq:loss_aware_obj}
\frac{1}{2}\left\|S\odot(X\widehat W-XW)\right\|_F^2,
\end{equation}
where $\odot$ denotes element-wise multiplication.

\begin{remark}[Fisher interpretation]
Following \citet{kim2025guidedquant}, we interpret
\eqref{eq:loss_aware_obj} through the empirical Fisher
information matrix. Let $\ell_n$ denote the loss on
calibration sequence $n$. The empirical Fisher block
for output channel $j$ is
\[
F_j=\frac{1}{N}\sum_{n=1}^{N}
(\nabla_{w_j}\ell_n)(\nabla_{w_j}\ell_n)^\top.
\]
Expanding~\eqref{eq:loss_aware_obj} yields
\begin{equation}
\label{eq:fisher}
\|S\odot(X\widehat W-XW)\|_F^2
=\sum_{j=1}^{m}\Delta w_j^\top H_j\Delta w_j,
\end{equation}
where $\Delta w_j=\widehat w_j-w_j$ and
\[
H_j=X^\top\operatorname{Diag}
(S_{:,j}\odot S_{:,j})X.
\]
By neglecting cross-token interactions within each
sequence, we obtain $F_j\approx H_j/N$.
We provide the detailed derivation in
Appendix~\ref{app:fisher}.
\end{remark}

Storing a separate Hessian for each output channel
is prohibitively expensive. Following GuidedQuant,
we partition the output channels into $g$ saliency
groups $\{\mathcal G_r\}_{r=1}^{g}$ and average the
channel-wise Hessians within each group,
\begin{equation}
\label{eq:grouped_guided_hessian}
\overline H_r=\frac{1}{|\mathcal G_r|}
\sum_{j\in\mathcal G_r}H_j,
\qquad r=1,\ldots,g.
\end{equation}
DuetQ processes each group independently by replacing
$H$ in Algorithm~\ref{alg:admmqplus} with $\overline H_r$
and restricting the weight and dual matrices to the
corresponding columns.

\subsection{Exact Codebook and Assignment Update}

The first subproblem in DuetQ,
\begin{equation}
\label{eq:codebook_projection}
\min_{\mathcal Q,\;Y\in\mathcal C(\mathcal Q)}
\|Y-A^k\|_F^2,
\end{equation}
is separable across output channels. For channel $j$, let
$c_1,\ldots,c_K$ denote the code values and
$a_i\in\{1,\ldots,K\}$ the assignment of entry $i$. The
corresponding projection becomes
\begin{equation}
\label{eq:kmeans}
\min_{\{c_\ell\},\,\{a_i\}}
\sum_{i=1}^{d}\left(A^k_{ij}-c_{a_i}\right)^2.
\end{equation}
This is one-dimensional $K$-means, which admits a globally
optimal solution via dynamic programming~\cite{wang2011ckmeans}.
After sorting the entries, an optimal clustering can be
represented by contiguous intervals. Dynamic programming
determines these intervals, whose means give the optimal code
values. A divide-and-conquer implementation solves the problem
in $\mathcal{O}(Kd\log d)$ time~\cite{gronlund2017fast}.

The same update naturally supports finer quantization
granularity. Suppose each channel is partitioned into
$G=d/t$ groups of $t$ consecutive entries for each group. Define the index set of group $g$ as
$\mathcal I_g=\{(g-1)t+1,\ldots,gt\}$, and assign each group
its own codebook $\{c_{g,1},\ldots,c_{g,K}\}$.
The channel-wise projection then decomposes into $G$
independent subproblems:
\begin{equation}
\label{eq:kmeans_fine_granularity}
\min_{\{c_{g,\ell}\},\,\{a_i\}_{i\in\mathcal I_g}}
\sum_{i\in\mathcal I_g}
\left(A^k_{ij}-c_{g,a_i}\right)^2,
\hspace{0.65em} g=1,\ldots,G.
\end{equation}
Because the groups have disjoint entries and separate codebooks, each subproblem can be solved independently using the same exact algorithm. 

\subsection{Extension to Affine Quantizers}

DuetQ naturally extends to affine quantization by constraining the reconstruction levels of each scalar codebook to be equally spaced. 
Specifically, for output channel $j$, we parameterize its codebook as
\[
\mathcal Q_j = \{\alpha + s\ell : \ell=0,\ldots,K-1\},
\]
where $\alpha\in\mathbb{R}$ and $s\in\mathbb{R}$ denote the offset and scale, respectively. 
This parameterization reduces the storage requirement from $K$ code values to two scalars per channel.

Under this constraint, the projection in~\eqref{eq:kmeans} jointly optimizes the offset, scale, and assignments, while the continuous and dual updates in Algorithm~\ref{alg:admmqplus} remain unchanged.
We solve the projection exactly using a branch-and-bound algorithm~\cite{land1960automatic} over the assignment boundaries of the sorted entries. 
A detailed description of the algorithm is provided in Appendix~\ref{app:affine_projection}.

The final codebook refitting step also admits a simple extension. 
Let $\mathbf q$ denote the fixed integer indices obtained from the final projection. 
The refitting problem for channel $j$ becomes
\begin{equation}
\label{eq:affine_refit}
\min_{\alpha\in\mathbb{R},\,s\in\mathbb{R}}
\frac{1}{2}
\left\|
X
\begin{bmatrix}
\mathbf{1}_d & \mathbf q
\end{bmatrix}
\begin{bmatrix}
\alpha \\ s
\end{bmatrix}
-Xw_j
\right\|_2^2,
\end{equation}
where $\mathbf{1}_d$ denotes the $d$-dimensional vector of ones. 
The corresponding normal equations form a $2\times2$ linear system, enabling efficient refitting for each output channel.

\begin{remark}[Relation to prior ADMM-based methods]
\citet{ye2018unified} apply ADMM to network pruning and quantization,
using predefined reconstruction levels for quantization and alternating
updates of assignments and centroids for weight clustering.
The learning--compression (LC) framework considers an end-to-end compression problem, where the exact
one-dimensional $K$-means has been used in its compression step~\cite{idelbayev2021lc}. This is the closest work to DuetQ to the best of our knowledge. Compared to LC, DuetQ applies to a layerwise quantization model \eqref{eq:admmq+_model} where all subproblems can be solved exactly. Building on this fact, we will establish the convergence theory of DuetQ for solving the nonconvex layer-wise PTQ problem, laying the theoretical foundation of the PTQ algorithm. We also extend DuetQ to affine quantizers in a natural way. Another important contribution of this paper is to demonstrate the empirically superior performance of DuetQ for extremely low-bit quantized LLMs with model parameters up to 14B.    

ADMM-Q~\cite{lucas2026admmq} shares the quadratic reconstruction
formulation but updates its affine grid separately and uses a
fixed codebook in its nonuniform extension.
In contrast, DuetQ jointly optimizes reconstruction levels and
assignments within each projection step for both quantizer families.
\end{remark}

\subsection{Convergence Analysis}\label{sec:convergence}

\begin{theorem}[Convergence of DuetQ]\label{thm:main}
Suppose that the subproblems in Algorithm~1 are solved exactly. If the positive penalty parameters satisfy
$\sigma_k\to\bar\sigma$ with $\lambda_{\max}(H)<\bar\sigma<\infty$, then
$\widehat{W}^T$ converges, as $T\to\infty$, to a point $W^\ast\in \mathcal{C}_K$, which is a local minimizer of the reconstruction problem~\eqref{eq:linear_obj}.
\end{theorem}
This is a simplified version of a general convergence result. We put the full version of the convergence theory and the corresponding proof in Appendix~\ref{app:convergence}.

\textbf{Effect of Phase II.} Let $f$ be the loss in~\eqref{eq:linear_obj}. Every exact refinement $Y_{\mathrm{out}}^T$ with fixed assignments satisfies $f(Y_{\mathrm{out}}^T)\le f(\widetilde Y^T)$.
Under Theorem~\ref{thm:main}, $XY_{\mathrm{out}}^T=XW^*$ and hence $f(Y_{\mathrm{out}}^T)=f(W^*)$ for all sufficiently large $T$, which means the refinement does not deteriorate the reconstruction performance. The proof is also given in Appendix~\ref{app:convergence}.

\section{Experiments}
\label{sec:experiments}

\begin{table*}[!t]
\centering
\caption{Per-channel 2-bit weight quantization with FP16 activations (W2A16). DuetQ-A uses an affine grid and DuetQ-N a nonuniform scalar codebook. Model headings report weight storage under a common format with packed 2-bit indices, eight bytes per output channel for reconstruction levels, and all other parameters in FP16. Bold scores mark the best quantized result for each model and metric.}
\label{tab:main-w2}
\begingroup
\footnotesize
\setlength{\tabcolsep}{4.8pt}
\renewcommand{\arraystretch}{1.31}
\begin{tabular}{ll*{9}{r}}
\toprule
& & \multicolumn{2}{c}{\textbf{Perplexity $\downarrow$}} & \multicolumn{7}{c}{\textbf{Six-task accuracy (\%) $\uparrow$}} \\
\cmidrule(lr){3-4}\cmidrule(l){5-11}
\textbf{Quantizer} & \textbf{Method} & \textbf{WikiText-2} & \textbf{C4} & \textbf{ARC-E} & \textbf{ARC-C} & \textbf{HellaS.} & \textbf{PIQA} & \textbf{WinoG.} & \textbf{BoolQ} & \textbf{Avg.} \\
& & & & {\scriptsize acc-n} & {\scriptsize acc-n} & {\scriptsize acc-n} & {\scriptsize acc-n} & {\scriptsize acc} & {\scriptsize acc} & \\
\midrule
\rowcolor{ptqmodel}
\multicolumn{11}{c}{\strut\textbf{OLMo-1B}\qquad FP16 2.192\,GiB $\rightarrow$ W2A16 0.445\,GiB \quad ($4.92\times$)} \\
\rowcolor{white}
 & FP16 reference & 11.975 & 11.436 & 57.41 & 31.06 & 62.92 & 75.14 & 59.91 & 61.83 & 58.04 \\
\hdashline[1.5pt/2pt]
\addlinespace[2pt]
\rowcolor{white}
Affine & GPTQ & 13307.859 & 1655.237 & 25.84 & 24.40 & 25.97 & 52.83 & 49.64 & 43.00 & 36.95 \\
 & ResComp & 77.793 & 34.309 & 31.99 & 24.40 & 37.70 & 58.49 & 50.67 & 61.74 & 44.17 \\
 & ADMM-Q & 56.607 & 35.218 & 40.03 & 23.81 & 38.06 & 62.73 & 52.01 & \textbf{62.02} & 46.44 \\
 & SignRound & 405.804 & 57.344 & 37.92 & 23.46 & 35.17 & 61.15 & 50.99 & 51.65 & 43.39 \\
\rowcolor{ptqours}
 & \textbf{DuetQ-A} & 39.263 & 23.650 & 43.69 & 25.68 & 45.34 & 67.30 & 52.09 & 61.68 & 49.30 \\
\midrule[0.3pt]
Nonuniform & GuidedQuant + LNQ & 42.427 & 29.665 & 38.26 & 24.40 & 42.73 & 65.07 & \textbf{54.62} & \textbf{62.02} & 47.85 \\
\rowcolor{ptqours}
 & \textbf{DuetQ-N} & \textbf{33.241} & \textbf{22.793} & \textbf{46.76} & \textbf{26.28} & \textbf{45.90} & \textbf{67.79} & 54.54 & 61.35 & \textbf{50.44} \\
\midrule
\rowcolor{ptqmodel}
\multicolumn{11}{c}{\strut\textbf{Mistral-7B-v0.3}\qquad FP16 13.500\,GiB $\rightarrow$ W2A16 2.136\,GiB \quad ($6.32\times$)} \\
\rowcolor{white}
 & FP16 reference & 5.352 & 7.962 & 78.24 & 52.30 & 80.43 & 82.26 & 73.88 & 82.08 & 74.87 \\
\hdashline[1.5pt/2pt]
\addlinespace[2pt]
\rowcolor{white}
Affine & GPTQ & 2803.353 & 1626.243 & 25.59 & 29.78 & 25.94 & 50.65 & 50.36 & 43.52 & 37.64 \\
 & ResComp & 40.659 & 14.847 & 58.38 & 33.70 & 56.46 & 71.87 & 61.40 & 70.61 & 58.74 \\
 & ADMM-Q & 16.757 & 15.765 & 55.22 & 30.46 & 55.85 & 69.26 & 63.22 & 71.16 & 57.53 \\
 & SignRound & 38.252 & 23.648 & 48.44 & 30.20 & 53.60 & 68.77 & 53.51 & 63.06 & 52.93 \\
\rowcolor{ptqours}
 & \textbf{DuetQ-A} & 8.837 & 11.277 & \textbf{64.98} & 36.18 & 66.44 & 75.79 & 66.54 & 75.81 & 64.29 \\
\midrule[0.3pt]
Nonuniform & GuidedQuant + LNQ & 9.447 & 12.221 & 63.76 & 36.01 & 64.73 & 75.14 & 65.04 & 70.67 & 62.56 \\
\rowcolor{ptqours}
 & \textbf{DuetQ-N} & \textbf{8.615} & \textbf{11.181} & 64.73 & \textbf{37.88} & \textbf{67.05} & \textbf{76.28} & \textbf{68.03} & \textbf{77.25} & \textbf{65.20} \\
\midrule
\rowcolor{ptqmodel}
\multicolumn{11}{c}{\strut\textbf{Qwen3-14B-Base}\qquad FP16 27.508\,GiB $\rightarrow$ W2A16 5.990\,GiB \quad ($4.59\times$)} \\
\rowcolor{white}
 & FP16 reference & 6.381 & 9.784 & 81.99 & 59.22 & 81.45 & 81.99 & 74.35 & 86.76 & 77.62 \\
\hdashline[1.5pt/2pt]
\addlinespace[2pt]
\rowcolor{white}
Affine & GPTQ & 6908.690 & 1263.197 & 24.41 & 25.68 & 24.66 & 50.22 & 50.67 & 43.00 & 36.44 \\
 & ResComp & 13.113 & 15.676 & 67.93 & 40.53 & 60.90 & 73.94 & 67.96 & 71.77 & 63.84 \\
 & ADMM-Q & 11.020 & 13.879 & 70.50 & 43.77 & 66.66 & 75.41 & 69.61 & 69.63 & 65.93 \\
 & SignRound & 33.169 & 29.210 & 55.77 & 34.13 & 53.32 & 68.99 & 60.06 & 53.79 & 54.34 \\
\rowcolor{ptqours}
 & \textbf{DuetQ-A} & 9.242 & 13.267 & \textbf{79.25} & 51.02 & \textbf{70.30} & 77.53 & 70.24 & \textbf{81.96} & 71.72 \\
\midrule[0.3pt]
Nonuniform & GuidedQuant + LNQ & 10.076 & 13.976 & 75.55 & 47.87 & 65.82 & 75.30 & \textbf{71.98} & 75.69 & 68.70 \\
\rowcolor{ptqours}
 & \textbf{DuetQ-N} & \textbf{9.218} & \textbf{13.120} & 79.17 & \textbf{52.13} & 70.16 & \textbf{78.13} & 71.03 & 81.19 & \textbf{71.97} \\
\bottomrule
\end{tabular}
\endgroup
\end{table*}

\subsection{Experimental Setup}

\textbf{Baselines.}
We compare DuetQ with five representative PTQ baselines.
GPTQ~\cite{frantar2023gptq} uses sequential quantization together with error compensation.
ResComp~\cite{li2026rethinking} incorporates a compensation-aware residual to keep the original full-precision layer \mbox{output} as the \mbox{reconstruction} target throughout sequential quantization.
Both employ affine quantization. 
ADMM-Q~\cite{lucas2026admmq} combines ADMM-based reconstruction with affine-grid refinement.
GuidedQuant with its LNQ solver~\cite{kim2025guidedquant} optimizes nonuniform scalar codebooks under a loss-aware reconstruction objective.
SignRound~\cite{cheng2024optimize} represents block-wise learning-based PTQ, optimizing quantization parameters through sign-based gradient updates.

For each comparison, ResComp, ADMM-Q, GuidedQuant + LNQ, and DuetQ share the same learned SpinQuant rotations~\cite{liu2025spinquant}; GPTQ and SignRound use their unrotated implementations.
For all methods, we keep the token embeddings and the output projection (\texttt{lm\_head}) in FP16.

\textbf{Models.}
We evaluate OLMo-1B~\cite{groeneveld2024olmo}, Mistral-7B-v0.3~\cite{jiang2023mistral7b}, and Qwen3-14B-Base~\cite{yang2025qwen3}, covering model scales from 1B to 14B parameters.
We consider 2-bit and 3-bit weight quantization, retaining FP16 activations and KV caches.

\textbf{Calibration Sets and Benchmarks.}
For each model, all methods use the same fixed calibration set of 128 sequences sampled from the C4 training split~\cite{raffel2020exploring}, each containing 2,048 tokens.

We evaluate zero-shot performance using the LM Evaluation
Harness~\cite{biderman2024lessons}.
We report length-normalized accuracy for ARC-Easy, ARC-Challenge,
HellaSwag, and PIQA, and standard accuracy for WinoGrande and BoolQ.
We report the arithmetic mean across all six tasks.

\begin{figure*}[!t]
  \centering
  \includegraphics[width=0.88\textwidth]{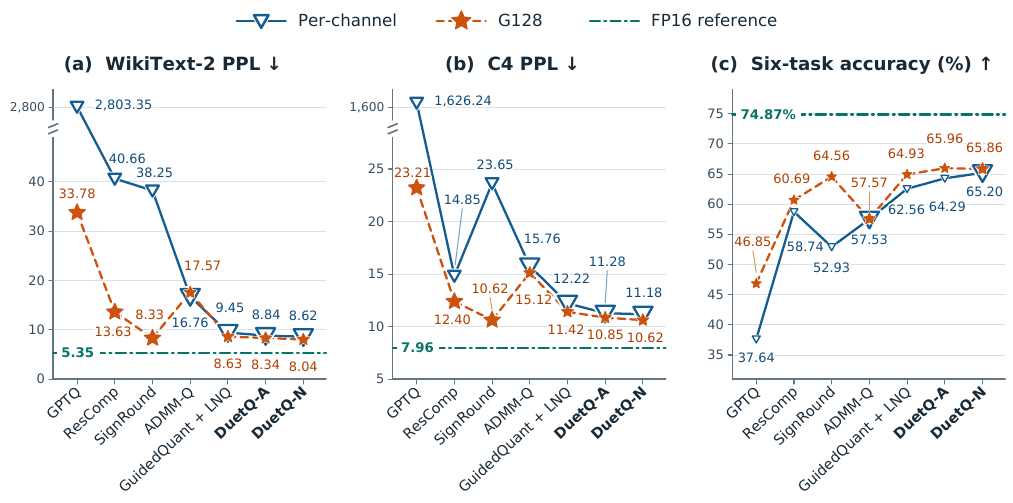}
  \caption{Effect of quantization granularity on Mistral-7B-v0.3 (W2A16).
  Triangles denote per-channel results and stars denote G128 results.
  Dash-dotted lines show the FP16 reference. The axis breaks in (a) and (b)
  accommodate GPTQ's high per-channel perplexity.}
  \label{fig:mistral-w2-granularity}
\end{figure*}

\textbf{Termination Criterion of DuetQ Algorithm.}
Let $H_d$ denote the Hessian used by the solver and $C=H_dW$. For each quadratic subproblem, we measure primal feasibility and stationarity using the relative residuals
\begin{equation}
\label{eq:relative_kkt_stop}
\begin{aligned}
r_{\mathrm p}&=\frac{\|\widehat W-Y\|_F}{\max\{\|\widehat W\|_F,\|Y\|_F,\delta\}},\\[3pt]
r_{\widehat W}&=\frac{\|H_d\widehat W-C+Z\|_F}{\max\{\|H_d\widehat W\|_F,\|C\|_F,\|Z\|_F,\delta\}},\\[3pt]
r_Y&=\frac{\operatorname{dist}(Z,\mathcal N_{\mathcal C_K}(Y))}{\max\{\|Z\|_F,\delta\}},
\end{aligned}
\end{equation}
where $\delta > 0$ prevents division by zero and $\mathcal N_{\mathcal C_K}(Y)$ is the normal cone to the adaptive scalar-codebook feasible set at $Y$. We stop when the relative KKT residual \mbox{$r_{\mathrm{KKT}}=\max\{r_{\mathrm p},r_{\widehat W},r_Y\}$} is at most $5\times10^{-4}$ or when we reach the iteration limit.

\subsection{Main Results}

As shown in Table~\ref{tab:main-w2}, per-channel W2A16 quantization reduces model weight storage by 78.2--84.2\% relative to FP16.
For Qwen3-14B-Base, the storage requirement falls from 27.51 to 5.99\,GiB.

Across all three models, \textbf{DuetQ-N} achieves the lowest perplexity on both WikiText-2 and C4 and the highest mean accuracy across the six zero-shot tasks.
Compared with the strongest baseline for each model and metric, it reduces perplexity by 8.5--21.7\% on WikiText-2 and 5.5--23.2\% on C4.
It also ranks first on 11 of the 18 model--task pairs.

\mbox{GuidedQuant + LNQ} achieves the highest mean accuracy among the baselines, trailing \textbf{DuetQ-N} by 2.59--3.27 percentage points.

Even with equally spaced levels, \textbf{DuetQ-A} outperforms all baselines and ranks second on all three aggregate metrics for every model.
It reduces WikiText-2 perplexity by 16.1--47.3\% relative to ADMM-Q, the strongest affine baseline on this metric.
The consistent advantage of \textbf{DuetQ-N} over \textbf{DuetQ-A} suggests that optimizing the four reconstruction levels independently yields further gains at 2 bits. We report 3-bit results for groups of 128 weights (G128) in Appendix~\ref{app:w3}.

\subsection{Ablation Study}

\textbf{Quantization granularity.}
Figure~\ref{fig:mistral-w2-granularity} compares per-channel and group-wise quantization (G128) on Mistral-7B-v0.3 at W2A16.
Using separate quantization parameters for each group of 128 weights increases storage costs but improves all three metrics for every method, with the sole exception of ADMM-Q's WikiText-2 perplexity.

The improvements are particularly pronounced for GPTQ, ResComp, and SignRound, whose WikiText-2 perplexities decrease by 98.8\%, 66.5\%, and 78.2\%, respectively.
These results suggest that affine quantizers can be particularly sensitive to quantization granularity at extremely low bit widths, where a single equally spaced grid may inadequately represent heterogeneous weight distributions within a channel.

Under per-channel quantization, DuetQ-N achieves the best performance across all three metrics.
Its mean accuracy even exceeds that of all competing baselines using G128.
Switching to G128 yields modest further gains for DuetQ-N, which retains the lowest perplexity on both datasets, while DuetQ-A narrowly surpasses it in mean accuracy.

\textbf{Effect of the KKT stopping tolerance.}
We investigate whether solving the optimization problem to higher precision translates into better model performance.
To this end, we vary the relative KKT tolerance for 2-bit per-channel quantization of OLMo-1B.
As shown in Table~\ref{tab:kkt-tolerance}, tighter tolerances consistently reduce reconstruction error at the expense of additional iterations.

The two coarser tolerances, $5\times10^{-3}$ and $10^{-3}$, yield higher perplexity on both datasets and slightly lower mean accuracy than $5\times10^{-4}$.
However, tightening the tolerance from $5\times10^{-4}$ to $10^{-4}$ increases the mean iteration count by 64.7\% while reducing reconstruction error by only 0.058\%.
WikiText-2 perplexity remains unchanged to three decimal places, while C4 perplexity rises slightly and mean accuracy falls by 0.09 percentage points.
These results suggest that a moderate tolerance of $5\times10^{-4}$ strikes a favorable balance between computational cost and model quality.

\begin{table}[!t]
  \centering
  \caption{Effect of the KKT tolerance on OLMo-1B (per-channel W2A16). We report the mean iteration count and the sum of loss-aware squared reconstruction errors (Raw SSE) across layers after FP16 export, excluding the damping term.}
  \label{tab:kkt-tolerance}
  \footnotesize
  \setlength{\tabcolsep}{2.40pt}
  \renewcommand{\arraystretch}{1.29}
  \begin{tabular}{lrrrrr}
    \toprule
    & \multicolumn{2}{c}{\textbf{Optimization}} & \multicolumn{2}{c}{\textbf{Perplexity} $\downarrow$} & \textbf{Acc.} $\uparrow$ \\
    \cmidrule(lr){2-3}\cmidrule(lr){4-5}\cmidrule(l){6-6}
    \textbf{Tolerance} & Iters. $\downarrow$ & Raw SSE $\downarrow$ & WikiText-2 & C4 & Avg. (\%) \\
    \midrule
    $5\times10^{-3}$ & \textbf{164.96} & 33,754.55 & 33.307 & 22.957 & 50.34 \\
    $10^{-3}$ & 271.63 & 33,706.37 & 33.425 & 22.880 & 50.43 \\
    \rowcolor{ptqours}
    $5\times10^{-4}$ & 326.88 & 33,673.78 & \textbf{33.241} & \textbf{22.793} & \textbf{50.44} \\
    $10^{-4}$ & 538.35 & \textbf{33,654.23} & \textbf{33.241} & 22.813 & 50.35 \\
    \bottomrule
  \end{tabular}
\end{table}

\subsection{Extension to Diffusion Models}
\label{sec:pixart}
\begin{figure*}[!t]
  \centering
  \captionsetup[subfigure]{font=scriptsize,justification=centering,skip=3pt}
  \edef\pixside{\the\dimexpr0.135\textwidth\relax}
  \edef\pixgap{\the\dimexpr\pixside*3/100\relax}
  \newcommand{\pixlabel}[1]{%
    \hbox{\rotatebox{90}{\makebox[\pixside][c]{\small\sffamily\bfseries #1}}}}
  \newcommand{\pixcolumn}[2]{%
    \begin{subfigure}[t]{\pixside}
      \vspace{0pt}\includegraphics[page=#1,width=\linewidth]{pixart_a800_columns.pdf}
      \caption{#2}
    \end{subfigure}}
  \begin{minipage}[t]{10pt}
    \vspace{0pt}\centering
    \vbox{\offinterlineskip
      \pixlabel{FP16}\vskip\pixgap
      \pixlabel{ViDiT-Q}\vskip\pixgap
      \pixlabel{DuetQ-N}}
  \end{minipage}\hspace{3pt}%
  \pixcolumn{1}{Duck on the water}\hspace{4pt}%
  \pixcolumn{2}{Vase by a window}\hspace{4pt}%
  \pixcolumn{3}{Train in a forest}\hspace{4pt}%
  \pixcolumn{4}{Surfer in a wave}
  \caption{PixArt-$\Sigma$ generations with matched COCO prompts and seeds. ViDiT-Q and DuetQ-N use W4A16.}
  \label{fig:pixart-w4}
\end{figure*}

A diffusion transformer reuses the same weights across denoising steps. We calibrate each layer on inputs spanning multiple noise levels and prompts.

We compare DuetQ-N with ViDiT-Q~\cite{zhao2025viditq} on PixArt-$\Sigma$ XL/2~\cite{chen2024pixart} at W4A16.
Following ViDiT-Q, we mitigate outliers by combining channel scaling
with a signed Hadamard rotation. For each of the 280 attention and
feedforward projections, both methods use the same positive diagonal
matrix $D$ and orthogonal matrix $R$.

Writing $Q$ for weight
quantization followed by dequantization, we have
\[
XW = (XD^{-1}R^\top)(RDW)
   \approx (XD^{-1}R^\top)Q(RDW),
\]
where the baseline applies affine round-to-nearest quantization once
to $RDW$. DuetQ-N jointly optimizes 16 reconstruction levels
and their assignments for each output channel.

Let $X_{p,t}$ denote the FP16 layer input for prompt $p$ at denoising
step $t$. Stacking the transformed inputs
$\widetilde X_{p,t}=X_{p,t}D^{-1}R^\top$ in~\eqref{eq:linear_obj}
yields the normalized Gram matrix
\[
H=\frac{1}{N}\sum_{p=1}^{P}\sum_{t=1}^{T}
  \widetilde X_{p,t}^{\top}\widetilde X_{p,t},
\]
where $N$ is the total number of input rows. We accumulate $H$ online
using the same $P=16$ calibration prompts and $T=10$ denoising steps
as the ViDiT-Q baseline. 

We evaluate how closely each quantized model reproduces FP16 generations.
We sample one caption per image from 10,000 COCO 2014 validation
images~\cite{lin2014microsoftcoco}. For each caption, all models use
the same seed and 20 denoising steps to generate a $1024\times1024$ image.
We use Clean-FID~\cite{parmar2022cleanfid} to compare the distributions
of quantized and FP16 generations. We also average the cosine similarity
between Inception features over matched image pairs.

\begin{table}[!t]
  \captionsetup{skip=4pt}
  \centering
  \caption{Fidelity to FP16 generations on PixArt-$\Sigma$ at W4A16
  across 10,000 matched prompts and seeds.}
  \label{tab:pixart-w4}
  \small
  \renewcommand{\arraystretch}{1.16}
  \setlength{\tabcolsep}{12pt}
  \begin{tabular}{lrr}
    \toprule
    \textbf{Method} & $\mathbf{FID}_{\mathrm{FP16}}\downarrow$ & \textbf{Cosine} $\uparrow$ \\
    \midrule
    ViDiT-Q & 10.32 & 0.8124 \\
    \rowcolor{ptqours}
    \textbf{DuetQ-N} & \textbf{3.40} & \textbf{0.9011} \\
    \bottomrule
  \end{tabular}
\end{table}

Relative to ViDiT-Q, DuetQ-N reduces FID to the FP16
reference by 67.0\% (Table~\ref{tab:pixart-w4}) and achieves higher
cosine similarity to FP16 on 93.82\% of the prompts.

\pagebreak
Figure~\ref{fig:pixart-w4}(b) illustrates this difference.
DuetQ-N preserves the flower stems visible through the glass vase
in the FP16 image.

\section{Future Work and Conclusion}

We propose DuetQ, a unified optimization framework for post-training quantization that jointly optimizes reconstruction levels and weight assignments.
DuetQ accommodates both nonuniform scalar codebooks and equally spaced affine quantizers.
By exploiting the quadratic reconstruction objective and the geometric structure of the quantization constraint, we establish the convergence of the sequence generated by DuetQ to a local minimizer.
Extensive experiments across three language model families demonstrate the effectiveness of DuetQ at extremely low bit widths.
We further extend DuetQ to diffusion transformers, demonstrating its ability to preserve the generation quality of the full-precision model under W4A16 quantization.

Our current implementation quantizes weights only.
We plan to extend DuetQ to activations and KV caches to further reduce runtime memory use, particularly during long-context inference.
We also aim to develop CUDA kernels for both quantizer families to translate lower storage requirements into faster inference.

\flushcolsend
\onecolumn
\appendix
\section{Additional Results}
\label{app:w3}
With 3-bit weights in groups of 128 (Table~\ref{tab:main-w3}), all methods retain most of the FP16 models' zero-shot accuracy.
The strongest baseline for each model falls just 0.36--1.56 percentage points short of FP16 in mean accuracy across the six tasks.

\textbf{DuetQ-N} achieves the lowest perplexity on both datasets for all three models and the highest mean accuracy on OLMo-1B and Mistral-7B.
On Qwen3-14B, it matches FP16 at 77.62\%, just behind \textbf{DuetQ-A} at 77.65\%.
GuidedQuant + LNQ achieves slightly lower perplexity than DuetQ-A in five of six comparisons, but DuetQ-A achieves higher mean accuracy on Mistral-7B and Qwen3-14B.
Among affine quantizers, DuetQ-A has the lowest perplexity and ranks first or ties for first in mean accuracy on every model.

\begin{table}[htbp!]
\centering
\caption{3-bit weight quantization with FP16 activations and groups of 128 weights (W3A16, G128). We use our G128 extension of GuidedQuant + LNQ. Bold scores indicate the best quantized result for each metric within each model.}
\label{tab:main-w3}
\begingroup
\footnotesize
\setlength{\tabcolsep}{5.0pt}
\renewcommand{\arraystretch}{1.50}
\begin{tabular}{ll*{9}{r}}
\toprule
& & \multicolumn{2}{c}{\textbf{Perplexity $\downarrow$}} & \multicolumn{7}{c}{\textbf{Six-task accuracy (\%) $\uparrow$}} \\
\cmidrule(lr){3-4}\cmidrule(l){5-11}
\textbf{Quantizer} & \textbf{Method} & \textbf{WikiText-2} & \textbf{C4} & \textbf{ARC-E} & \textbf{ARC-C} & \textbf{HellaS.} & \textbf{PIQA} & \textbf{WinoG.} & \textbf{BoolQ} & \textbf{Avg.} \\
& & & & {\scriptsize acc-n} & {\scriptsize acc-n} & {\scriptsize acc-n} & {\scriptsize acc-n} & {\scriptsize acc} & {\scriptsize acc} & \\
\midrule
\rowcolor{ptqmodel}
\multicolumn{11}{c}{\strut\textit{OLMo-1B}} \\
\rowcolor{white}
 & FP16 reference & 11.975 & 11.436 & 57.41 & 31.06 & 62.92 & 75.14 & 59.91 & 61.83 & 58.04 \\
\hdashline[1.5pt/2pt]
\addlinespace[2pt]
\rowcolor{white}
Affine & GPTQ & 20.858 & 16.859 & 52.15 & 30.12 & 58.32 & 73.88 & 55.09 & 60.58 & 55.02 \\
 & ResComp & 15.175 & 14.335 & 53.87 & \textbf{30.38} & 58.07 & 73.50 & 57.46 & 52.11 & 54.23 \\
 & ADMM-Q & 15.123 & 14.183 & 54.25 & 29.10 & 57.50 & 73.18 & 56.83 & 59.17 & 55.00 \\
 & SignRound & 14.483 & 13.532 & 54.88 & 29.35 & 58.95 & 74.37 & 57.54 & 58.20 & 55.55 \\
\rowcolor{ptqours}
 & \textbf{DuetQ-A} & 14.041 & 13.195 & 54.00 & 29.52 & 59.13 & \textbf{74.65} & \textbf{58.72} & 62.17 & 56.37 \\
\midrule[0.3pt]
Nonuniform & GuidedQuant + LNQ & 13.858 & 13.096 & 55.47 & 29.86 & 59.73 & 74.54 & 58.17 & 61.96 & 56.62 \\
\rowcolor{ptqours}
 & \textbf{DuetQ-N} & \textbf{13.481} & \textbf{12.806} & \textbf{55.60} & 30.20 & \textbf{59.99} & 74.27 & 58.48 & \textbf{62.29} & \textbf{56.81} \\
\midrule
\rowcolor{ptqmodel}
\multicolumn{11}{c}{\strut\textit{Mistral-7B-v0.3}} \\
\rowcolor{white}
 & FP16 reference & 5.352 & 7.962 & 78.24 & 52.30 & 80.43 & 82.26 & 73.88 & 82.08 & 74.87 \\
\hdashline[1.5pt/2pt]
\addlinespace[2pt]
\rowcolor{white}
Affine & GPTQ & 6.137 & 8.632 & 73.57 & 47.44 & 77.91 & 80.41 & \textbf{72.53} & 79.69 & 71.93 \\
 & ResComp & 5.790 & 8.424 & \textbf{78.41} & 49.66 & 77.57 & 80.20 & 71.98 & 82.05 & 73.31 \\
 & ADMM-Q & 5.832 & 8.447 & 77.15 & 49.40 & 77.38 & 80.96 & 71.82 & \textbf{82.72} & 73.24 \\
 & SignRound & 5.725 & 8.376 & 75.80 & 48.98 & 78.16 & 80.79 & 72.14 & 81.01 & 72.81 \\
\rowcolor{ptqours}
 & \textbf{DuetQ-A} & 5.683 & 8.328 & 77.61 & 48.81 & 78.06 & 80.30 & 72.38 & \textbf{82.72} & 73.31 \\
\midrule[0.3pt]
Nonuniform & GuidedQuant + LNQ & 5.625 & 8.298 & 77.23 & 49.32 & 78.24 & 80.85 & 72.22 & 81.65 & 73.25 \\
\rowcolor{ptqours}
 & \textbf{DuetQ-N} & \textbf{5.583} & \textbf{8.233} & 77.65 & \textbf{50.85} & \textbf{78.68} & \textbf{81.34} & 71.11 & 81.77 & \textbf{73.57} \\
\midrule
\rowcolor{ptqmodel}
\multicolumn{11}{c}{\strut\textit{Qwen3-14B-Base}} \\
\rowcolor{white}
 & FP16 reference & 6.381 & 9.784 & 81.99 & 59.22 & 81.45 & 81.99 & 74.35 & 86.76 & 77.62 \\
\hdashline[1.5pt/2pt]
\addlinespace[2pt]
\rowcolor{white}
Affine & GPTQ & 7.447 & 10.772 & 80.01 & 55.72 & 78.72 & 79.92 & 71.90 & 83.43 & 74.95 \\
 & ResComp & 6.963 & 10.477 & 81.40 & 56.48 & 78.54 & 80.85 & 74.43 & 86.48 & 76.36 \\
 & ADMM-Q & 6.888 & 10.332 & 83.84 & 60.07 & 78.88 & 80.58 & 72.30 & 87.03 & 77.12 \\
 & SignRound & 7.066 & 10.533 & 82.53 & 58.70 & 78.86 & 81.01 & 74.35 & 84.92 & 76.73 \\
\rowcolor{ptqours}
 & \textbf{DuetQ-A} & 6.802 & 10.275 & \textbf{84.13} & 59.81 & 79.64 & 81.18 & 73.72 & \textbf{87.40} & \textbf{77.65} \\
\midrule[0.3pt]
Nonuniform & GuidedQuant + LNQ & 6.812 & 10.249 & 82.95 & 58.70 & 79.32 & 80.74 & \textbf{75.22} & 86.61 & 77.26 \\
\rowcolor{ptqours}
 & \textbf{DuetQ-N} & \textbf{6.701} & \textbf{10.161} & 83.50 & \textbf{60.49} & \textbf{79.93} & \textbf{81.28} & 74.74 & 85.78 & 77.62 \\
\bottomrule
\end{tabular}
\endgroup
\end{table}

\clearpage
\section{Fisher Interpretation}
\label{app:fisher}

Consider a linear layer with weights $W\in\mathbb{R}^{d\times m}$ and
$N$ calibration sequences of $T$ tokens each. For sequence $n$, let
$X^{(n)}\in\mathbb{R}^{T\times d}$ denote the layer input, with row
$t$ given by $(x_t^{(n)})^\top$. Let $M^{(n)}=X^{(n)}W$ and
$S^{(n)}=\partial\ell_n/\partial M^{(n)}$, where $\ell_n$ is the
language modeling loss for the entire sequence. Stacking the inputs and
gradients across sequences gives $X\in\mathbb{R}^{NT\times d}$ and
$S\in\mathbb{R}^{NT\times m}$.

\paragraph{Quadratic form of the gradient-scaled reconstruction loss.}
Let $\Delta w_j=\widehat w_j-w_j$ denote the weight perturbation for
output channel $j$. Expanding the squared error gives
\begin{equation}
\label{eq:expansion}
\begin{aligned}
\|S\odot(X\widehat W-XW)\|_F^2
&=\sum_{j=1}^{m}\sum_{n=1}^{N}\sum_{t=1}^{T}
  \bigl(S_{tj}^{(n)}\langle x_t^{(n)},\Delta w_j\rangle\bigr)^2\\
&=\sum_{j=1}^{m}\Delta w_j^\top
  \left(\sum_{n=1}^{N}\sum_{t=1}^{T}
  (S_{tj}^{(n)})^2 x_t^{(n)}(x_t^{(n)})^\top\right)\Delta w_j\\
&=\sum_{j=1}^{m}\Delta w_j^\top H_j\Delta w_j.
\end{aligned}
\end{equation}
Thus, $H_j$ is a sum of weighted Gram matrices, one per sequence,
\[
H_j=\sum_{n=1}^{N}H_j^{(n)},\qquad
H_j^{(n)}=(X^{(n)})^\top D_j^{(n)}X^{(n)},\qquad
D_j^{(n)}=\operatorname{diag}\!\bigl((S_{1j}^{(n)})^2,\ldots,(S_{Tj}^{(n)})^2\bigr).
\]
In practice, we process one sequence at a time. A single forward and
backward pass per sequence gives the activation gradients for all target
layers. At each token position, we average the squared gradients over
the output channels in each saliency group. In a separate forward pass,
we use these averages as the diagonal entries of the group's weighting
matrix and accumulate the weighted Gram matrices across sequences.
By linearity, this is equivalent to averaging the individual $H_j$
within each group.

\paragraph{Connection to the empirical Fisher.}
Since the same weights are used at every token position, the chain rule gives
\[
\nabla_{w_j}\ell_n=\sum_{t=1}^{T}v_{tj}^{(n)},\qquad
v_{tj}^{(n)}=S_{tj}^{(n)}x_t^{(n)}.
\]
Expanding the empirical Fisher block for output channel $j$ yields
\[
\begin{aligned}
F_j
&=\frac{1}{N}\sum_{n=1}^{N}
  (\nabla_{w_j}\ell_n)(\nabla_{w_j}\ell_n)^\top\\
&=\frac{1}{N}\underbrace{\sum_{n=1}^{N}\sum_{t=1}^{T}
  v_{tj}^{(n)}(v_{tj}^{(n)})^\top}_{H_j}
  +\frac{1}{N}\sum_{n=1}^{N}\sum_{\substack{t,u=1\\t\ne u}}^{T}
  v_{tj}^{(n)}(v_{uj}^{(n)})^\top.
\end{aligned}
\]
The second term contains outer products of gradient contributions from
distinct token positions within the same sequence. Omitting these
cross-token terms gives $F_j\approx H_j/N$. Each $v_{tj}^{(n)}$ still
depends on the loss of the entire sequence. The approximation enters
only in the Fisher interpretation. The reconstruction identity
in~\eqref{eq:expansion} holds exactly.

\clearpage
\section{Branch and Bound for Affine Quantizers}
\label{app:affine_projection}

We illustrate how DuetQ-A solves the projection subproblem~\eqref{eq:codebook_projection}
for 2-bit per-channel quantization. 
It can be extended to higher bit width and finer granularity naturally.
Let $x_1\leq\cdots\leq x_d$ be the sorted entries of one column of $A^k$. We jointly optimize the offset $\alpha$, scale $s$, and assignment indices $\mathbf q$ by solving
\begin{equation}
\label{eq:affine_branch_bound}
\min_{\alpha,s\in\mathbb R,\,\mathbf q\in\{0,1,2,3\}^d}
\sum_{i=1}^{d}(x_i-\alpha-sq_i)^2.
\end{equation}

\textbf{Representing assignments by cuts.}
We may assume $s\geq0$ by reversing the level indices if necessary.
For a fixed grid, we assign each entry to the nearest level, choosing the smaller index in a tie.
This partitions the sorted inputs into four consecutive, possibly empty intervals.
Hence three integer cuts $\mathbf r=(r_1,r_2,r_3)$ suffice to encode an optimal assignment,
\[
0\leq r_1\leq r_2\leq r_3\leq d,\qquad
q_i=\sum_{\ell=1}^{3}\mathbf{1}\{i>r_\ell\}.
\]

\textbf{Fitting the grid for fixed cuts.}
Fixing $\mathbf r$ reduces~\eqref{eq:affine_branch_bound} to a two-variable
least-squares problem. 
Let $\bar x$ and $\bar q$ denote the means of the inputs and assignment indices, respectively, and define
\[
S=\sum_{i=1}^{d}(x_i-\bar x)^2,\qquad
C=\sum_{i=1}^{d}(x_i-\bar x)(q_i-\bar q),\qquad
V=\sum_{i=1}^{d}(q_i-\bar q)^2.
\]
Minimizing over $\alpha$ gives $\alpha=\bar x-s\bar q$. Substituting this expression
into the objective yields $S-2sC+s^2V$. 
Therefore, the optimal grid and its corresponding objective are
\[
s^\star=\frac{C}{V},\qquad
\alpha^\star=\bar x-s^\star\bar q,\qquad
E^\star(\mathbf r)=S-\frac{C^2}{V}.
\]
Since $S$ is independent of the cuts, minimizing $E^\star(\mathbf r)$ is equivalent to
maximizing the gain $G(\mathbf r)=C^2/V$.

\textbf{Evaluating a cut triple in constant time.}
To avoid scanning all $d$ entries for each candidate, we precompute the centered prefix
sums $U(t)=\sum_{i=1}^{t}(\bar x-x_i)$, with $U(0)=0$.
Using $\sum_{i=1}^{d}(x_i-\bar x)=0$ and the cut representation, we obtain
\begin{equation}
\label{eq:C_with_r}
\begin{aligned}
C(\mathbf r)
&=\sum_{i=1}^{d}(x_i-\bar x)q_i
 =\sum_{\ell=1}^{3}\sum_{i=r_\ell+1}^{d}(x_i-\bar x)\\
&=\sum_{\ell=1}^{3}\sum_{i=1}^{r_\ell}(\bar x-x_i)
 =\sum_{\ell=1}^{3}U(r_\ell).
\end{aligned}
\end{equation}
The indices $0,1,2,3$ occur $r_1$, $r_2-r_1$, $r_3-r_2$, and $d-r_3$ times, respectively.
Thus,
\[
\sum_{i=1}^{d}q_i=3d-r_1-r_2-r_3,\qquad
\sum_{i=1}^{d}q_i^2=9d-r_1-3r_2-5r_3.
\]
It follows that
\begin{equation}
\label{eq:V_with_r}
V(\mathbf r)=\sum_{i=1}^{d}q_i^2-\frac{1}{d}\left(\sum_{i=1}^{d}q_i\right)^2
=5r_1+3r_2+r_3-\frac{(r_1+r_2+r_3)^2}{d}.
\end{equation}

After sorting and computing $U$, we can evaluate each triple in $\mathcal O(1)$ time using three prefix sums.
To avoid evaluating all $\binom{d+3}{3}$ triples, we next bound the maximum gain over entire regions of the search space.

\newpage
\textbf{Branching and pruning.}
We search for the cut triple with the largest gain. Each box contains a set of candidate triples.
Evaluating its corners can improve the current solution, but a better triple may lie inside the box.
To rule out this possibility, we construct a convex upper bound that we can check at the same corners.

\textbf{1. Initialize the search.}
Each cut $r_\ell$ initially ranges from $0$ to $d$, with $r_1\leq r_2\leq r_3$.
To keep all split points integral, we let $h$ denote the interval width before clipping and initialize it to the smallest power of two at least $d$.
Clipping each interval to $[0,d]$ gives the initial box
\[
h=2^{\lceil\log_2 d\rceil},\qquad a_\ell=0,\qquad
I_\ell=[a_\ell,b_\ell],\quad b_\ell=\min\{a_\ell+h,d\},\qquad
\mathcal B=I_1\times I_2\times I_3=[0,d]^3.
\]
For a constant assignment ($V=0$), we take $s=0$ and $\alpha=\bar x$, giving zero gain.
We therefore initialize $G_{\mathrm{best}}=0$ with $\mathbf r=(0,0,0)$.

\textbf{2. Evaluate the corner gains.}
Choosing one endpoint of each interval gives eight corners. Let $\mathcal V$ contain those satisfying
$r_1\leq r_2\leq r_3$. We evaluate $G$ at each such corner and retain the best triple found so far.
A candidate $\mathbf r$ improves on the best gain $G_{\mathrm{best}}$ exactly when
\begin{equation}
\label{eq:affine_improvement}
F(\mathbf r):=C(\mathbf r)^2-G_{\mathrm{best}}V(\mathbf r)>0.
\end{equation}

\textbf{3. Construct a supporting line on each interval.}
We interpolate $U$ linearly between consecutive integers. On $[t-1,t]$, the slope is $\bar x-x_t$.
Since the $x_t$ are sorted, these slopes never increase, so $U$ is concave.
For $b_\ell-a_\ell\geq2$, let $m_\ell=\lfloor(a_\ell+b_\ell)/2\rfloor$.
Any slope between the left and right slopes at $m_\ell$ is a \emph{supergradient}, meaning that
the corresponding line through $(m_\ell,U(m_\ell))$ lies above or on the graph of $U$.
We use the average of the two slopes,
\[
g_\ell=\frac{U'_-(m_\ell)+U'_+(m_\ell)}{2}
=\bar x-\frac{x_{m_\ell}+x_{m_\ell+1}}{2},\qquad
U(t)\leq L_\ell(t):=U(m_\ell)+g_\ell(t-m_\ell),\quad t\in I_\ell.
\]
If $b_\ell-a_\ell=1$, then $U$ is already affine on $I_\ell$, so we set $L_\ell=U$ there.

\textbf{4. Bound the possible improvement.}
Since $U$ is concave and $U(0)=U(d)=0$, it is nonnegative on $[0,d]$.
By~\eqref{eq:C_with_r}, $0\leq C(\mathbf r)=\sum_{\ell=1}^3 U(r_\ell)\leq\sum_{\ell=1}^3 L_\ell(r_\ell)$.
Squaring this bound in~\eqref{eq:affine_improvement} gives
\begin{equation}
\label{eq:affine_box_bound}
F(\mathbf r)\leq B(\mathbf r):=
\left(\sum_{\ell=1}^{3}L_\ell(r_\ell)\right)^2-G_{\mathrm{best}}V(\mathbf r).
\end{equation}

\textbf{5. Prune the box using the corner bounds.}
Since the square of an affine function is convex, $V$ is concave, and $G_{\mathrm{best}}\geq 0$, the upper bound $B$ is convex in $\mathbf r$.
Consequently, it suffices to evaluate $B$ at the eight corners of the box to obtain an upper bound on $F$.
Let $\mathcal V$ denote the set of these corners. 
We have
\[
F(\mathbf r)\leq B(\mathbf r)
\leq \max_{\mathbf v\in\mathcal V} B(\mathbf v).
\]
If this maximum is non-positive, no cut triple within the box can improve upon $G_{\mathrm{best}}$, and we safely discard the box.

\textbf{6. Subdivide the remaining boxes.}
For $h>1$, we bisect each interval before clipping. With $h'=h/2$, the child intervals take the form
\[
a'_\ell\in\{a_\ell,a_\ell+h'\},\qquad
I'_\ell=[a'_\ell,\min\{a'_\ell+h',d\}].
\]
Of the eight combinations, we retain those with $a'_1\leq a'_2\leq a'_3<d$.
These cover every feasible triple, including cuts at $d$ and on shared boundaries.
We repeat from Step~2 with width $h'$. 
At $h=1$, every integer triple is a corner, so Step~2 suffices.
The best triple found solves~\eqref{eq:affine_branch_bound} globally in exact arithmetic.

\clearpage
\section{Theoretical Analysis}\label{app:convergence}

\subsection{Convergence Theory of DuetQ}\label{app:formulation}

For a matrix set $\mathcal{A}$, let $\proj_{\mathcal A}(B)=\arg\min_{V\in\mathcal A} \frac{1}{2}\|V-B\|_F^2$. For a vector set $A$, let $\proj_{A}(b)=\arg\min_{v\in A}\frac{1}{2} \|v - b\|_2^2$. Also, we define 
\begin{equation*}
    f(\widehat{W}) = \frac{1}{2} \|X \widehat{W} - XW \|_F^2.
\end{equation*}
For simplicity, we consider the following optimization problem, which is equivalent to the original reconstruction problem \eqref{eq:linear_obj} 
\begin{equation}\label{eq:split}
    \min_{\widehat{W},Y}\ f(\widehat{W})+\mathbb{I}_{\mathcal{C}_K}(Y)
    \qquad\text{s.t.}\qquad \widehat{W}=Y.
\end{equation}
For problem~\eqref{eq:linear_obj}, let $H=X^\top X$ and let $T$ denote the number of Phase~I iterations performed in Algorithm~\ref{alg:admmqplus}. It is obvious that Phase I of Algorithm \ref{alg:admmqplus} has the following equivalent form
\begin{enumerate}
\item Initialize $\widehat{W}^0=W$, $Z^0=0$, and $C=HW$.
\item For $k=0,\cdots,T-1$, perform the following iterations:
\begin{equation}\label{eq:updates}
     \begin{aligned}
         Y^{k+1}&\in \proj_{\mathcal{C}_K}\left(\widehat{W}^k+\frac{Z^k}{\sigma_k} \right),\\
         (H+\sigma_k I)\widehat{W}^{k+1}&=C+\sigma_kY^{k+1}-Z^k,\\
         Z^{k+1}&=Z^k+\sigma_k(\widehat{W}^{k+1}-Y^{k+1}),
     \end{aligned}
\end{equation}
where the first update can be obtained by solving one dimensional $K$-means problems for each column.
\item At the end of Phase I, let
\begin{equation}\label{eq:finalprojection}
   \widetilde Y^T\in\proj_{\mathcal C_K}(\widehat W^T).
\end{equation}
\end{enumerate}

Based on these iterations, we can get the following convergence result.
\begin{theorem}[Convergence and local optimality]\label{thm:full}
Let $H\succeq0$ be fixed and $L=\lambda_{\max}(H)$. Suppose that both subproblems in~\eqref{eq:updates} are solved exactly at every iteration. Assume that the positive penalties satisfy
\begin{equation}\label{eq:penalty}
    \sigma_k\longrightarrow\bar\sigma,\qquad L<\bar\sigma<\infty.
\end{equation}
Then there exists $W^*\in \mathcal{C}_K$ such that:
\begin{enumerate}[label=(\roman*)]
    \item The entire sequence converges:
    \begin{equation}\label{eq:convergence}
         \widehat{W}^k\to W^*,\qquad Y^k\to W^*,\qquad
         Z^k\to Z^*=-H(W^*-W).
    \end{equation}
    
    \item The limit satisfies
    \begin{equation}\label{eq:fixedpoint}
         W^*\in\proj_{\mathcal{C}_K}\!\left(W^*-\frac{H(W^*-W)}{\bar\sigma}\right),
    \end{equation}
    and $W^*$ is a local minimizer of the original reconstruction problem~\eqref{eq:linear_obj}.
    
    \item Convergence is asymptotically $R$-linear: there exist constants $\gamma>0$, $\rho\in(0,1)$, and an integer $k_0\ge1$ such that
    \begin{equation}\label{eq:rate}
     \|\widehat{W}^k-W^*\|_F + \|Y^k-W^*\|_F + \|Z^k-Z^*\|_F
     \le \gamma \rho^{k-k_0},\qquad k\ge k_0.
    \end{equation}
    Moreover, the projection at the end of Phase I satisfies
    \begin{equation}\label{eq:outputbound}
       \|\widetilde Y^T-W^*\|_F\le 2\|\widehat W^T-W^*\|_F,
    \end{equation}
    so $\widetilde Y^T$ also converges $R$-linearly to $W^*$.
\end{enumerate}
\end{theorem}

For~\eqref{eq:split}, the fixed-penalty results of \cite{li2015} give whole-sequence convergence to a stationary point when $\sigma>\sqrt{2}L$ and a cluster point exists, while those of \cite{themelis2020} give this conclusion for $\sigma>L$ under bounded level sets of $f+\mathbb{I}_{\mathcal{C}_K}$. In this paper, Theorem~\ref{thm:full} exploits the quadratic objective and finite union of subspaces to allow varying penalties satisfying~\eqref{eq:penalty} and further proves convergence to a local minimizer at an asymptotic $R$-linear rate without assuming boundedness.

Before we start the proof, we first transform the optimization problem into a vector formulation and investigate its feasible set structure.

\subsection{Vector Formulation and Feasible Set Structure}\label{app:structure}

Let $W=[w_1,\ldots,w_m]$ and $\widehat W=[\widehat w_1,\ldots,\widehat w_m]$ and define
\[
 \mathcal D_K=\{v\in\mathbb R^d:\lvert\{v_1,\ldots,v_d\}\rvert\le K\}.
\]
Then the matrix constraint is therefore
$\widehat W\in\mathcal C_K$ if and only if $\widehat w_j\in\mathcal D_K$ for every $j=1,\ldots,m$. Moreover, 
\begin{equation*}
    \begin{aligned}
        f(\widehat{W}) &= \frac{1}{2}\lVert X\widehat W-XW\rVert_F^2 \\
        &= \frac{1}{2}\sum_{j=1}^m\lVert X\widehat w_j-Xw_j\rVert_2^2 \\
        &= \frac12\sum_{j=1}^m(\widehat w_j-w_j)^\top H(\widehat w_j-w_j).
    \end{aligned}
\end{equation*}
Since both the objective and the feasible set separate across columns, minimizing $f$ over $\mathcal C_K$ is equivalent to solving the independent vector problems
\begin{equation}\label{eq:channel-problems}
    \min_{\widehat w_j\in\mathcal D_K}\ g(\widehat{w}_j) := \frac12(\widehat w_j-w_j)^\top H(\widehat w_j-w_j),
    \qquad j=1,\cdots,m.
\end{equation}
This naturally leads to the next optimization problem
\begin{equation}\label{eq:vector-problem}
    \min_{\widehat w\in\mathcal D_K}\ g(\widehat w)
    \qquad\Longleftrightarrow\qquad
    \min_{\widehat w,y\in\mathbb R^d}\ g(\widehat w)+\mathbb I_{\mathcal D_K}(y)
    \quad\text{s.t.}\quad \widehat w=y.
\end{equation}

To further conduct convergence analysis for this problem, we first investigate the structure of the feasible set $\mathcal{D}_K$.
\begin{lemma}[Finite union of linear subspaces]\label{lem:union}
    Let $\mathbf1_d$ be the all-ones vector in $\mathbb R^d$, and define
    \[
     \mathcal U=\{\operatorname{range}(P):P\in\{0,1\}^{d\times K},\
                                      P\mathbf1_K=\mathbf1_d\}.
    \]
    Then $\mathcal U$ is finite, each $U \in \mathcal{U}$ is a linear subspace of $\mathbb R^d$, and the feasible set satisfies
    \begin{equation}\label{eq:union}
        \mathcal D_K=\bigcup_{U\in\mathcal U}U.
    \end{equation}
    In particular, $\mathcal D_K$ is nonempty and closed.
\end{lemma}

\begin{proof}
For $v\in\mathcal D_K$, denote its distinct entries by
$\alpha_1,\ldots,\alpha_r$, where $1\le r\le K$. Define $c = (c_1, \cdots, c_K)^\top \in\mathbb R^K$ and $P = (P_{il})_{d\times K}\in\{0,1\}^{d\times K}$ by
\[
    c_\ell=
    \begin{cases}
        \alpha_\ell,&1\le\ell\le r,\\
        0,&r<\ell\le K,
    \end{cases}
    \qquad
    P_{i\ell}=
    \begin{cases}
        1,&1\le\ell\le r\ \text{and}\ v_i=\alpha_\ell,\\
        0,&\text{otherwise}.
    \end{cases}
\]
Distinctness of the $\alpha_\ell$ implies that each row of $P$ has exactly one entry equal to one. Hence $P\mathbf1_K=\mathbf1_d$, and $(Pc)_i=\sum_{\ell=1}^K P_{i\ell}c_\ell=v_i$ for every $i$. Thus $v=Pc\in\operatorname{range}(P)\subseteq\bigcup_{U\in\mathcal U}U$. That means $\mathcal D_K\subseteq\bigcup_{U\in\mathcal U}U$.

Let $v\in\bigcup_{U\in\mathcal U}U$. Then there exist $P$ and $c\in\mathbb R^K$ such that $v=Pc$. For each $i$, the unique index $\ell_i$ with $P_{i\ell_i}=1$ gives $v_i=c_{\ell_i}$. Therefore
\[
 \{v_1,\ldots,v_d\}\subseteq\{c_1,\ldots,c_K\},
 \qquad
 \lvert\{v_1,\ldots,v_d\}\rvert\le K,
\]
so $v\in\mathcal D_K$. The two inclusions prove~\eqref{eq:union}. That means $\bigcup_{U\in\mathcal U}U\subseteq\mathcal D_K$. This completes the proof.
\end{proof}

\subsection{Proof of Theorem~\ref{thm:full}}\label{app:proof}
We give the proof of the full version of convergence result in this subsection.
\begin{proof}
\noindent (i)
Consider the augmented Lagrangian of the problem~\eqref{eq:vector-problem}
\begin{equation}\label{eq:vector-al}
    L_\sigma(\widehat w,y;z)
    =g(\widehat w)+\mathbb I_{\mathcal D_K}(y)+z^\top(\widehat w-y)
    +\frac{\sigma}{2}\lVert\widehat w-y\rVert^2.
\end{equation}
Applying ADMM, we obtain the following update iterations
\begin{equation}\label{eq:vector-admm}
    \begin{aligned}
        y^{k+1}&\in\operatorname*{arg\,min}_{y\in\mathbb R^d}
                     L_{\sigma_k}(\widehat w^k,y;z^k),\\
        \widehat w^{k+1}&\in\operatorname*{arg\,min}_{\widehat w\in\mathbb R^d}
                     L_{\sigma_k}(\widehat w,y^{k+1};z^k),\\
        z^{k+1}&=z^k+\sigma_k(\widehat w^{k+1}-y^{k+1}).
    \end{aligned}
\end{equation}
By solving the two subproblems, we get
\begin{equation*}
    y^{k+1} \in \proj_{\mathcal D_K}
             \!\left(\widehat w^k+\frac{z^k}{\sigma_k}\right).
\end{equation*}
\begin{equation}\label{eq:admm-stationarity}
    0=H(\widehat w^{k+1}-w)+z^k
       +\sigma_k(\widehat w^{k+1}-y^{k+1}).
\end{equation}
Combining~\eqref{eq:admm-stationarity} with the last update step in~\eqref{eq:vector-admm}, we can eliminate $y^{k+1}$ and obtain
\begin{equation}\label{eq:multiplier-update}
    z^{k+1}=-H(\widehat w^{k+1}-w).
\end{equation}
Substituting $z^k$ in \eqref{eq:admm-stationarity} by the above equation, we further obtain
\begin{equation}
    (H+\sigma_k I)\widehat w^{k+1}=H\widehat w^k+\sigma_k y^{k+1}.
\end{equation}
Let $\Delta_k=\widehat w^{k+1}-\widehat w^k$. By subtracting $H \widehat{w}^{k+1}$ and $H \widehat{w}^k$, we obtain
\begin{equation}\label{eq:increments}
    y^{k+1}-\widehat w^k=\left(I+\frac{H}{\sigma_k}\right)\Delta_k,
    \qquad
    \widehat w^{k+1}-y^{k+1}=-\frac{H}{\sigma_k}\Delta_k.
\end{equation}
These inspire us to control $y^{k+1}-\widehat w^k$ and $\widehat w^{k+1}-y^{k+1}$ based on $\Delta_k$.

For $\sigma>L$, let $R_\sigma=\sigma I-H\succ0$ and $\lVert a\rVert_{R_\sigma}^2=a^\top R_\sigma a$. For every $y\in\mathcal D_K$, we consider the following function by using \eqref{eq:multiplier-update} to substitute $z$ in augmented Lagrangian \eqref{eq:vector-al}
\begin{equation*}
    \begin{aligned}
        L_\sigma(v,y;-H(v-w))
        &= g(v)+\langle H(v-w),y-v\rangle+\frac{\sigma}{2}\lVert v-y\rVert^2\nonumber\\
        &= \frac12 v^\top H v - v^\top H w + \frac12 w^\top H w + v^\top H y - v^\top H v - w^\top Hy + w^\top Hv + \frac{\sigma}{2} \|v-y\|^2 \\
        &= -\frac{1}{2} v^\top Hv + \frac{1}{2} w^\top Hw + v^\top Hy - w^\top Hy + \frac{1}{2}y^\top Hy - \frac{1}{2}y^\top Hy + \frac{\sigma}{2} \|v-y\|^2 \\
        &= \frac{1}{2} \|y-w\|_H^2 - \frac{1}{2} \|v-y\|_H^2 + \frac{\sigma}{2} \|v-y\|^2 \\
        &= g(y)+\frac12\lVert v-y\rVert_{R_\sigma}^2.
    \end{aligned}
\end{equation*}
Further define
\begin{equation}\label{eq:potential}
    \Phi_\sigma(v)
    =\min_{y\in\mathcal D_K}L_\sigma(v,y;-H(v-w))
    =\min_{y\in\mathcal D_K}\left\{g(y)+\frac12\lVert v-y\rVert_{R_\sigma}^2\right\}.
\end{equation}
This is well-defined because the objective is continuous and coercive in $y$ on the nonempty closed set $\mathcal D_K$.

Since $\sigma_k \to \bar{\sigma}$ and $\bar{\sigma} > L$, we can choose $L<\sigma_-<\bar\sigma<\sigma_+<\infty$ and $k_1$ such that $\sigma_k\in[\sigma_-,\sigma_+]$ for $k\ge k_1$. For $k \ge k_1$, we consider
\begin{equation*}
    E_k := \Phi_{\sigma_k}(\widehat w^k) = \min_{y\in\mathcal{D}_K} L_{\sigma_k} (\widehat{w}^k,y;-H(\widehat{w}^k-w)).
\end{equation*}
By solving the first subproblem in \eqref{eq:vector-admm}, we obtain
\begin{equation*}
    E_k = g(y^{k+1})+\frac12\lVert\widehat w^k-y^{k+1}\rVert_{R_{\sigma_k}}^2 \ge 0, \quad \forall k \ge k_1.
\end{equation*}
Therefore,
\begin{equation*}
    \begin{aligned}
        E_k-E_{k+1} &\ge E_k - \left( g(y^{k+1}) + \frac{1}{2}\| \widehat{w}^{k+1}-y^{k+1}\|_{R_{\sigma_{k+1}}}^2 \right) \\
        &= \frac12\left(\lVert\widehat w^k-y^{k+1}\rVert_{R_{\sigma_k}}^2-\lVert\widehat w^{k+1}-y^{k+1}\rVert_{R_{\sigma_{k+1}}}^2\right).
    \end{aligned}
\end{equation*}
By substituting \eqref{eq:increments} into the above equation, we get
\begin{equation*}\label{eq:descentmatrix}
    \begin{aligned}
        E_k-E_{k+1} &\ge \frac{1}{2} \left[ \Delta_k^\top\left(I+\frac{H}{\sigma_k}\right)^\top R_{\sigma_k}\left(I+\frac{H}{\sigma_k}\right)\Delta_k - \Delta_k^\top \frac{H^\top}{\sigma_k}R_{\sigma_{k+1}}\frac{H}{\sigma_k}\Delta_k \right] \\
        &= \frac{1}{2} \Delta_k^\top \left[ \sigma_kI +H - \frac{1}{\sigma_k}H^2 - \frac{1}{\sigma_k^2}H^3 - \frac{\sigma_{k+1}}{\sigma_k^2}H^2+\frac{1}{\sigma_k^2}H^3 \right]\Delta_k \\
        &= \frac{1}{2} \Delta_k^\top\left[ \sigma_kI+H-\frac{\sigma_k+\sigma_{k+1}}{\sigma_k^2}H^2 \right]\Delta_k
    \end{aligned}
\end{equation*}
Since $\sigma_k \ge \sigma_{-} > L=\lambda_{\max}(H)$ for $k \ge k_1$, it holds that $\sigma_kI \succeq LI\succeq H$. Thus,
\begin{equation*}
    \begin{aligned}
        E_k - E_{k+1} &\ge \frac{1}{2} \Delta_k^\top\left[ \sigma_kI+H-\frac{\sigma_k+\sigma_{k+1}}{\sigma_k^2}\sigma_kH\right]\Delta_k \\
        &= \frac{1}{2}\Delta_k^\top \left[ \sigma_kI - \frac{\sigma_{k+1}}{\sigma_k}H \right]\Delta_k \\
        &\ge \frac{1}{2} \Delta_k^\top \left[ \sigma_kI-\frac{\sigma_{k+1}}{\sigma_k}LI \right]\Delta_k \\
        &= \frac{1}{2}\left( \sigma_k-\frac{\sigma_{k+1}L}{\sigma_k} \right) \|\Delta_k\|^2
    \end{aligned}
\end{equation*}
Since $\sigma_k-\sigma_{k+1}L/\sigma_k \to \bar{\sigma}-L > \sigma_{-} - L $, there exists an integer $k_2>0$, such that for $k \ge k_2 \ge k_1$, it holds that
\begin{equation*}
    \sigma_k-\frac{\sigma_{k+1}L}{\sigma_k} \ge \frac{\sigma_{-}-L}{2}.
\end{equation*}
Therefore, for $k \ge k_2$, with $c_0=(\sigma_--L)/4>0$, we have
\begin{equation}\label{eq:Ek-lower-bound}
    E_k - E_{k+1} \ge c_0 \|\Delta_k\|^2 \ge 0.
\end{equation}
By monotone convergence theorem, there exists $E_\infty \ge0$ such that $E_k \to E_\infty$. Moreover, by telescoping, we have
\begin{equation*}
    \sum_{k=k_2}^\infty \|\Delta_k\|^2 \le \frac{1}{c_0}(E_{k_2}-E_\infty) < \infty,
\end{equation*}
which implies that $\Delta_k \to 0$.

For $k\ge k_2$, by Lemma \ref{lem:union}, there exists a subspace $U_k\in\mathcal{U}$ containing $y^{k+1}$. Because $y^{k+1}$ attains the minimum in \eqref{eq:potential} at $v=\widehat{w}^k$ and $\sigma=\sigma_k$, we have
\begin{equation}\label{eq:poential-decomposition}
    \begin{aligned}
        E_k-b_{U_k}
        &=\Phi_{\sigma_k}(\widehat{w}^k)-b_{U_k}\\
        &=g(y^{k+1})-b_{U_k}+\frac12\lVert \widehat{w}^k-y^{k+1}\rVert_{R_{\sigma_k}}^2 .
    \end{aligned}
\end{equation}
Both terms on the right are nonnegative. We first consider to bound the second term. For $k \ge k_2$, we have $0\prec R_{\sigma_k}\preceq\sigma_+ I$. By \eqref{eq:increments}, 
\begin{equation}\label{eq:second-term}
    \begin{aligned}
        \frac12\lVert \widehat{w}^k-y^{k+1}\rVert_{R_{\sigma_k}}^2
        &\le\frac{\sigma_+}{2}\left\|\left(I+\frac{H}{\sigma_k}\right)\Delta_k\right\|^2\\
        &\le\frac{\sigma_+}{2}\left(1+\frac{L}{\sigma_k}\right)^2\lVert \Delta_k\rVert^2 \\
        &\le 2\sigma_+\lVert \Delta_k\rVert^2 .
    \end{aligned}
\end{equation}

Next we focus on the first term. For $U=\mathrm{range}(P)$, set $\Pi_U:=P(P^\top P)^\dagger P^\top$. For each $U \in \mathcal{U}$ and $g(y)=1/2\|y-w\|_H^2$, choose
\[
 v_U\in\arg\min_{y\in U}g(y),\qquad b_U:=g(v_U).
\]
This is well-defined since $H \succeq 0$ and $U$ is a linear subspace. The first-order optimality condition for minimizing $g$ over the linear subspace $U$ gives
\[
 \langle \nabla g(v_U),h\rangle=0\quad\text{for every }h\in U,
 \qquad\text{or equivalently}\qquad \Pi_U\nabla g(v_U)=0.
\]
Since $y, v_U \in U$, we have $\Pi_U(y-v_U)=y-v_U$. Expanding the following quadratic form gives
\[
    \begin{aligned}
        g(y)-b_U
        &=g(y)-g(v_U)\\
        &=\langle \nabla g(v_U),y-v_U\rangle+\frac12(y-v_U)^\top H(y-v_U)\\
        &= \langle \nabla g(v_U),\Pi_U(y-v_U)\rangle + \frac12(y-v_U)^\top\Pi_UH\Pi_U(y-v_U) \\
        &= \langle \Pi_U\nabla g(v_U),y-v_U\rangle + \frac12(y-v_U)^\top\Pi_UH\Pi_U(y-v_U) \\
        &=\frac12(y-v_U)^\top\Pi_UH\Pi_U(y-v_U).
    \end{aligned}
\]
Define $A_U:=\Pi_UH\Pi_U$. Obviously, this is a symmetric semidefinite positive matrix. Based on its Moore-Penrose inverse $A_U^\dagger$, we can further obtain
\begin{equation*}
    \begin{aligned}
        g(y)-b_U
        &=\frac12(y-v_U)^\top A_U(y-v_U)\\
        &=\frac12(y-v_U)^\top A_UA_U^\dagger A_U(y-v_U)\\
        &=\frac12\bigl(A_U(y-v_U)\bigr)^\top A_U^\dagger\bigl(A_U(y-v_U)\bigr)\\
        &=\frac12\bigl(\Pi_UH(y-w-v_U+w)\bigr)^\top A_U^\dagger\bigl(\Pi_UH(y-w-v_U+w)\bigr)\\
        &=\frac12\bigl(\Pi_U(\nabla g(y)-\nabla g(v_U))\bigr)^\top A_U^\dagger\bigl(\Pi_U(\nabla g(y)-\nabla g(v_U))\bigr)\\
        &=\frac12\bigl(\Pi_U\nabla g(y)\bigr)^\top A_U^\dagger\bigl(\Pi_U\nabla g(y)\bigr)\\
        &\le\frac12\lVert A_U^\dagger\rVert_2\,\lVert \Pi_U\nabla g(y)\rVert^2 .
    \end{aligned}
\end{equation*}
Since $\mathcal{U}$ is finite and $A_U$ depends only on $H$ and $U$, we obtain the following inequality
\begin{equation}\label{eq:PL-inequality}
    0\le g(y)-b_U\le\kappa\lVert \Pi_U\nabla g(y)\rVert^2,\qquad
    \kappa:=\frac12\max_{U\in\mathcal{U}}\lVert A_U^\dagger\rVert_2<\infty,
    \quad y\in U,\ U\in\mathcal{U}.
\end{equation}

Moreover, since $y_{k+1} \in U_k \subset \mathcal{D}_K$, by the updates \eqref{eq:vector-admm} and \eqref{eq:potential}, we have
\[
 y^{k+1}\in\arg\min_{y\in U_k}\left\{g(y)+\frac12\lVert \widehat{w}^k-y\rVert_{R_{\sigma_k}}^2\right\}.
\]
Based on the first optimality condition, for any $h\in U_k$, it holds that
\[
 \langle \nabla g(y^{k+1})+R_{\sigma_k}(y^{k+1}-\widehat{w}^k),h\rangle=0,\qquad h\in U_k.
\]
Equivalently, by \eqref{eq:increments},
\[
    \begin{aligned}
        \Pi_{U_k}\nabla g(y^{k+1})
        &=-\Pi_{U_k}R_{\sigma_k}(y^{k+1}-\widehat{w}^k)\\
        &=-\Pi_{U_k}(\sigma_k I-H)\left(I+\frac{H}{\sigma_k}\right)\Delta_k \\
        &=-\Pi_{U_k}\left(\sigma_k I-\frac{H^2}{\sigma_k}\right)\Delta_k.
    \end{aligned}
\]
For each eigenvalue $\lambda$ of $H$ and $k \ge k_2$, we have $0\le\lambda\le L<\sigma_k$, so $0<\sigma_k-\lambda^2/\sigma_k\le\sigma_+$. Consequently,
\begin{equation}
    \lVert \Pi_{U_k}\nabla g(y^{k+1})\rVert
    \le\left\|\sigma_k I-\frac{H^2}{\sigma_k}\right\|_2\lVert \Delta_k\rVert
    \le\sigma_+\lVert \Delta_k\rVert.
\end{equation}

By substituting this inequality into \eqref{eq:PL-inequality}, it holds that
\[
    0\le g(y^{k+1})-b_{U_k}\le\kappa\lVert \Pi_{U_k}\nabla g(y^{k+1})\rVert^2
    \le\kappa\sigma_+^2\lVert \Delta_k\rVert^2.
\]
Combined with \eqref{eq:second-term}, the inequality in \eqref{eq:poential-decomposition} can be further derived
\begin{equation}
    0\le E_k-b_{U_k}\le c_1\lVert \Delta_k\rVert^2,\qquad
    c_1:=\kappa\sigma_+^2+2\sigma_+>0,\qquad k\ge k_2 .
\end{equation}

Since $\Delta_k \to 0$, it holds that $b_{U_k} \to E_\infty$. By the finiteness of $\mathcal{U}$, there exists $k_3\ge k_2$, such that $b_{U_k} = E_\infty$ for each $k \ge k_3$. Combining with \eqref{eq:Ek-lower-bound}, also by the monotonicity of $E_k$, we have
\begin{equation*}
    0 \le E_{k+1} - E_\infty \le E_k-E_\infty  \le c_1\|\Delta_k\|^2 \le \frac{c_1}{c_0} (E_k-E_{k+1}), \quad \forall k \ge k_3.
\end{equation*}
Based on this equation, rearrange and set $q=c_1/(c_1+c_0)\in(0,1)$:
\begin{equation*}\label{eq:geometric}
    E_{k+1}-E_\infty\le q(E_k-E_\infty),\qquad k\ge k_3.
\end{equation*}
Thus,
\begin{equation*}
    0\le E_k-E_\infty
    \le q^{k-k_3}(E_{k_3}-E_\infty),\qquad k\ge k_3.
\end{equation*}
Since $E_{k+1}\ge E_\infty$, by \eqref{eq:Ek-lower-bound},
\[
    c_0\lVert\Delta_k\rVert^2
    \le E_k-E_{k+1}
    \le E_k-E_\infty
    \le q^{k-k_3}(E_{k_3}-E_\infty).
\]
This gives
\begin{equation}\label{eq:increments-bound}
    \|\Delta_k\| \le a_0 \rho^{k-k_3}, \quad a_0=\sqrt{\frac{E_{k_3}-E_\infty}{c_0}}, \quad \rho=\sqrt{q}\in (0,1), \quad \forall k \ge k_3.
\end{equation}
For integers $n>k\ge k_3$,
\[
    \widehat w^n-\widehat w^k
    =\sum_{i=k}^{n-1}(\widehat w^{i+1}-\widehat w^i)
    =\sum_{i=k}^{n-1}\Delta_i.
\]
So we further get
\begin{equation}\label{eq:w-rate}
    \|\widehat w^n-\widehat w^k\| \le \sum_{i=k}^{n-1}\lVert\Delta_i\rVert \le a_0\sum_{i=k}^{n-1}\rho^{i-k_3} =a_0\rho^{k-k_3}\sum_{r=0}^{n-k-1}\rho^r =\frac{a_0}{1-\rho}\rho^{k-k_3}(1-\rho^{n-k})\le\frac{a_0}{1-\rho}\rho^{k-k_3}
\end{equation}
Thus, we can obtain that $\{\widehat{w}^k\}$ is a Cauchy sequence. There exists $w^* \in \mathbb{R}^d$ such that $\widehat{w}^k \to w^*.$ Moreover, by \eqref{eq:increments}, we get that $y^k \to w^*$. Since $y^k \in \mathcal{D}_K$ and $\mathcal{D}_K$ is closed, it gives that $w^* \in \mathcal{D}_K$. Furthermore, by $\eqref{eq:multiplier-update}$, it gives that $z^k \to z^*=-H(w^*-w)$. 

\noindent (ii)
For every fixed $v\in\mathcal D_K$, the exact projection in~\eqref{eq:vector-admm} gives
\[
    \left\|y^{k+1}-\left(\widehat w^k-\frac{H(\widehat w^k-w)}{\sigma_k}\right)\right\|^2
    \le
    \left\|v-\left(\widehat w^k-\frac{H(\widehat w^k-w)}{\sigma_k}\right)\right\|^2.
\]
Using the convergence result in (i), we obtain
\begin{equation}\label{eq:fixedpoint-ineq}
    \left\| w^*-\left(w^*-\frac{H(w^*-w)}{\bar{\sigma}}\right) \right\|^2 \le \left\| v-\left(w^*-\frac{H(w^*-w)}{\bar{\sigma}}\right) \right\|^2.
\end{equation}
This proves
\begin{equation}\label{eq:vectorfixed}
    w^*\in\proj_{\mathcal D_K}\!\left(w^*-\frac{H(w^*-w)}{\bar\sigma}\right).
\end{equation}
By expanding \eqref{eq:fixedpoint-ineq}, we get that
\begin{equation*}\label{eq:vi}
    \langle H(w^*-w),v-w^*\rangle
    +\frac{\bar\sigma}{2}\lVert v-w^*\rVert^2\ge0,
    \quad(v\in\mathcal D_K).
\end{equation*}
Suppose $U \in \mathcal{U}$ containing $w^*$. For any $h \in U$, let $v=w^* \pm th \in U, t>0$. Then,
\begin{equation*}
    \bigl|\langle H(w^*-w),h\rangle\bigr|
    \le\frac{\bar\sigma}{2}t\lVert h\rVert^2.
\end{equation*}
Letting $t\downarrow0$ yields $\langle H(w^*-w),h\rangle=0$ for every $h\in U$. For any $v\in U$, the exact quadratic expansion then gives
\begin{equation}\label{eq:subspace-minimizer}
    g(v)-g(w^*)
    =\langle H(w^*-w),v-w^*\rangle
    +\frac12(v-w^*)^\top H(v-w^*)
    \ge0.
\end{equation}
Hence $w^*$ minimizes $g$ on every subspace in $\mathcal U$ that contains it.

For a subspace $U$ not containing $w^*$, it holds that
$\operatorname{dist}(w^*,U)=\lVert w^*-\Pi_{U}w^*\rVert>0$.
There are only finitely many such subspaces. So we can choose $\varepsilon>0$ smaller than all these distances. Then every $v\in\mathcal D_K$ with $\lVert v-w^*\rVert<\varepsilon$ must belong to a subspace that contains $w^*$. Combined with \eqref{eq:subspace-minimizer}, the local optimality of \eqref{eq:vector-problem} can be established.

\noindent (iii)
For $w$-iteration, we already know its convergence rate according to \eqref{eq:w-rate}. For $z$-iteration, \eqref{eq:multiplier-update} gives
\begin{equation*}
    \|z^k-z^*\| = \|-H(\widehat{w}^k-w) + H(w^*-w)\| \le L\|\widehat{w}^k-w^*\| \le \frac{La_0}{1-\rho} \rho^{k-k_3}, \quad \forall k \ge k_3+1.
\end{equation*}
For $y$-iteration, combined with \eqref{eq:increments} and \eqref{eq:increments-bound}, also for $k\ge k_3+1$ we have
\begin{equation*}
    \begin{aligned}
        \|y^k-w^*\| &= \|y^k-\widehat{w}^k + \widehat{w}^k-w^*\| \\
        &\le \|\frac{H}{\sigma_{k-1}} \Delta_{k-1} \| + \|\widehat{w}^k-w^*\| \\
        &\le \frac{L}{\sigma_-}\|\Delta_{k-1}\| + \|\widehat{w}^k-w^*\| \\
        &\le (\frac{La_0}{\sigma_- \rho} + \frac{a_0}{1-\rho}) \rho^{k-k_3}.
    \end{aligned}
\end{equation*}
Combined all the upper bounds for each column, we can get the desired convergence rate \eqref{eq:rate}. 

Finally, we consider each column $\widetilde{y}^T$ of $\widetilde{Y}^T$. Since the Frobenius norm is separable for each column, the final return should also satisfy 
\begin{equation*}
    \widetilde{y}^T \in \proj _{\mathcal{D}_K}(\widehat{w}^T).
\end{equation*}
By $w^* \in \mathcal{D}_K$ and the property of projection, it holds that
\begin{equation*}
    \|\widetilde{y}^T - \widehat{w}^T\| \le \|w^* - \widehat{w}^T\|.
\end{equation*}
This gives 
\begin{equation*}
    \|\widetilde{y}^T - w^*\| \le \|\widetilde{y}^T - \widehat{w}^T\| + \|\widehat{w}^T - w^*\| \le 2\|\widehat{w}^T - w^*\|,
\end{equation*}
which completes the proof.

\end{proof}

\subsection{Codebook Refinement}
For the objective function $f(V)=1/2\|XV-XW\|_F^2$ in \eqref{eq:linear_obj}, suppose at iteration $T$, we obtain the following output of Phase I
\begin{equation}\label{eq:end-of-phase-i}
    \widetilde{Y}^T \in \proj_{\mathcal{C}_K}(\widehat{W}^T).
\end{equation}
For $j$th column of $\widetilde{Y}^T$, let $P_{j,T} \in \{0,1\}^{d\times K}$ be its corresponding assignment matrix and define
\begin{equation*}
    \mathcal{S}_T:=\{[P_{1,T}c_1, \cdots, P_{m,T}c_m] \mid c_j \in \mathbb{R}^K, 1\le j \le m\}.
\end{equation*}
Clearly, we have $\widetilde{Y}^T \in \mathcal{S}_T$ and $\mathcal{S}_K \subset \mathcal{C}_T$. The Phase II of Algorithm \eqref{alg:admmqplus} is equivalent to 
\begin{equation}
    Y_{\mathrm{out}}^T\in\underset{V\in\mathcal S_T}{\operatorname{argmin}}\ f(V).
    \label{eq:refit}
\end{equation}

\begin{proposition}[Nonincrease of the reconstruction loss]
    For every $T\ge 1$, every projection $\widetilde Y^T$ in \eqref{eq:finalprojection}, and every $Y_{\mathrm{out}}^T$ in \eqref{eq:refit}, it holds that
    \begin{equation}\label{eq:gain}
        f(Y_{\mathrm{out}}^T)\le f(\widetilde Y^T).
    \end{equation}
\end{proposition}

\begin{proof}
Sine $\widetilde{Y}^T \in \mathcal{S}_T$ and 
\begin{equation*}
    Y^T_{\mathrm{out}} \in \arg\min_{V\in \mathcal{S}_T} f(V),
\end{equation*}
we immediately obtain
\begin{equation*}
    f(Y^T_{\mathrm{out}}) \le f(\widetilde{Y}^T).
\end{equation*}
This completes the proof.
\end{proof}

\begin{theorem}
    Under the same conditions of Theorem \ref{thm:full}, there exists a finite $T_0$ such that, for every $T \ge T_0$, it holds that
    \begin{equation}\label{eq:attainment}
        XY_{\mathrm{out}}^T=XW^*,
        \qquad f(Y_{\mathrm{out}}^T)=f(W^*),
    \end{equation}
    where $W^*$ be the limit of $\widehat W^T$ in Theorem \ref{thm:full}.
\end{theorem}

\begin{proof}
    We first show that, for any sufficiently large $T$, every subspace $\mathcal{S}_T$ obtained from $\widetilde{Y}^T$ must contain $W^*$. We prove it by contradiction. Assume this claim fails. Then for any $T' > 0$, there exists $T>T'$ such that $W^* \notin \mathcal{S}_T$. Moreover, by Lemma \ref{lem:union}, there are only finite $\mathcal{S}_T$. Thus, we can choose a subsequence $\{T_k\}$, such that 
    \[
        \widetilde Y^{T_k}\in\mathcal S_{T_k}=\mathcal S
        \quad\text{for every }k,\qquad W^*\notin\mathcal S.
    \]
    However, by \eqref{eq:convergence} and \eqref{eq:outputbound}, it holds that
    \[
        \|\widetilde Y^T-W^*\|_F\le 2\|\widehat W^T-W^*\|_F \to 0.
    \]
    Since $\mathcal{S}$ is closed, we should have $W^* \in \mathcal{S}$. This is a contradiction. So the claim holds true.

    Based on the claim, there exists $T_0>0$, such that $W^* \in \mathcal{S}_T$ for $T>T_0$. Since $W^* \in \mathcal{S}_T \subset \mathcal{C}_K$, $W^*$ should be a local minimizer for $f$ over $\mathcal{S}_T$ according to Theorem \ref{thm:full}. Since $f$ is convex and $\mathcal{S}_T$ is a linear space, $W^*$ should further be a global minimizer of $f$ over $\mathcal{S}_T$. That means
    \begin{equation*}
        \{W^*, Y^T_{\mathrm{out}}\} \subset \arg\min_{V\in \mathcal{S}_T} f(V).
    \end{equation*}
    By the first order optimality condition, it holds that
    \begin{equation*}
        \langle H(W^*-W),D\rangle_F = \langle H(Y^T_{\mathrm{out}}-W), D\rangle_F=0, \qquad \forall D\in \mathcal{S}_T.
    \end{equation*}
    By subtracting the two equations, we obtain
    \begin{equation*}
        \langle H(W^* - Y^T_{\mathrm{out}}), D\rangle_F=0.
    \end{equation*}
    Since $W^*, Y^T_{\mathrm{out}} \in \mathcal{S}_T$, by setting $D=W^* - Y^T_{\mathrm{out}}$, we have
    \begin{equation*}
        0=\langle H(W^* - Y^T_{\mathrm{out}}),W^* - Y^T_{\mathrm{out}} \rangle_F = \|X(W^* - Y^T_{\mathrm{out}})\|_F^2.
    \end{equation*}
    Hence $XW^*=XY^T_{\mathrm{out}}$, which immediately gives $f(W^*) = f(Y^T_{\mathrm{out}})$.
\end{proof}

\end{document}